\documentclass[11pt,a4paper]{article}
\usepackage[margin=25mm]{geometry}
\usepackage[T1]{fontenc}
\usepackage{lmodern,amsmath,amssymb,graphicx,subcaption,multirow,booktabs,rotating}
\usepackage[ruled]{algorithm2e}
\usepackage[numbers,sort&compress]{natbib}
\usepackage[hidelinks]{hyperref}
\usepackage{orcidlink}
\allowdisplaybreaks[2]
\graphicspath{{figures/}}
\def\mathbi#1{\textbf{\em #1}}
\title{Image Moments for Digital Pathology: Evaluating Tchebichef Moments as Robust Features for Breast Cancer Histopathology}
\author{Keun Woo Kim$^{1}$\orcidlink{0009-0001-4884-2173} \and Barmak Honarvar Shakibaei Asli$^{2,*}$\orcidlink{0000-0003-1519-9596}}
\date{}
\begin{document}
\maketitle
\begin{center}\small
$^{1}$ Centre for Computational Engineering Sciences, Faculty of Engineering and Applied Sciences, Cranfield University, Building 52, 45 College Rd, Cranfield, Wharley End, Bedfordshire MK43 0AL, United Kingdom\\
$^{2}$ Faculty of Engineering and Science, School of Engineering, University of Greenwich, London and South East University Group, Medway Campus, Central Avenue, Chatham Maritime, ME4 4TB, United Kingdom\\[4pt]
$^{*}$Corresponding author: \href{mailto:b.honarvarshakibaeiasli@greenwich.ac.uk}{b.honarvarshakibaeiasli@greenwich.ac.uk}\\
\end{center}
\begin{abstract}
\noindent
\textbf{Background and Objective:} Image moments remain relevant in medical image analysis; however, their applicability to whole-slide histopathology images is underexplored. Whole-slide images are gigapixel-scale and highly heterogeneous, which poses significant challenges for efficient, robust, and scalable feature extraction. This study aims to investigate the suitability of Tchebichef moments as a compact and computationally efficient feature representation for breast cancer histopathological image analysis.

\noindent
\textbf{Methods:} A multiple instance learning framework was employed to perform breast cancer classification using haematoxylin and eosin–stained microscopy images. Features were extracted using Tchebichef moments and quaternion Tchebichef moments and compared with deep features derived from convolutional neural networks. Classification was performed using support vector machine, random forest, and k-nearest neighbour classifiers. Robustness was evaluated under image degradations, including noise, blur, and compression artefacts.

\noindent
\textbf{Results:} The combination of low- and high-order Tchebichef moments achieved an exploratory maximum test-set classification accuracy of 80\% using a support vector machine, comparable to deep learning-based features while requiring substantially fewer features. Tchebichef moment-based features demonstrated favourable retention of classification accuracy under increasing levels of noise and artefact corruption, particularly when combined with a support vector machine. Feature extraction times remained in the sub-millisecond range, indicating high computational efficiency.

\noindent
\textbf{Conclusions:} Tchebichef moments provide a robust and efficient feature representation for breast cancer histopathological image analysis. Their competitive performance, strong robustness to image degradation, and low computational cost motivate further evaluation in computational pathology pipelines.

\end{abstract}



\section{Introduction}
Breast cancer is the most common cancer type in the UK and the second leading cause of cancer-related mortality among women~\cite{CRUK}. Pathological examination of tissue biopsies continues to be the diagnostic gold standard, as radiological imaging alone cannot reliably distinguish malignant from benign lesions~\cite{loibl2024early}. However, manual assessment of histopathological slides is labour-intensive, time-consuming, and susceptible to both inter- and intra-observer variability~\cite{factors_difference, ai_review}. These limitations create bottlenecks in diagnostic workflows, motivating the development of computational tools that can support pathologists and improve efficiency.

Advances in digital and computational pathology have demonstrated that deep learning models can help mitigate these challenges by enabling automated analysis of whole-slide images (WSIs), improving diagnostic accuracy, reducing observer bias, and supporting consistent clinical decision-making~\cite{golatkar2018classification, wang2022improved, zhao2022application}. Despite these benefits, widespread clinical adoption of deep learning methods remains limited. Two major obstacles are (i) the lack of interpretability, which complicates trust and regulatory acceptance~\cite{yoon2022machine}, and (ii) the high computational cost of state-of-the-art models, particularly vision transformers, which require substantial processing resources~\cite{nauen2025transformer}. Additionally, as WSIs are composed of tiles of high-resolution scans of glass slides, resulting in giga-pixel images, this further limits the use of large vision models such as the DINOv3 model~\cite{simeoni2025dinov3, liu2025does}.

Traditional handcrafted feature descriptors have been explored as an alternative or complementary approach to deep features, offering improved interpretability and reduced computational complexity~\cite{alhindi2018, tripathi2020ensembling, huang2022fusing, baqain2025comparative}. However, many conventional handcrafted features are designed to capture only specific image characteristics, such as texture, morphology, structure, or colour, resulting in limited representational capacity when used in isolation. Consequently, effective analysis often requires combining multiple feature types in a "bag-of-features" framework, which increases both the complexity of feature extraction pipelines and the difficulty of feature selection. In contrast, mathematical feature descriptors, such as image moments, provide a compact representation that captures global image information in a unified manner, offering a principled and potentially more efficient alternative to conventional handcrafted features~\cite{kim2025filter}.

Image moments are mathematical feature descriptors that provide a compact representation of global image characteristics, offering a distinct advantage over conventional handcrafted features that typically capture only a single type of low-level or local information. Image moment-based methods have been explored in medical image analysis~\cite{degiuseppe2025orthogonal, gomathinayagam2017analysis, anghelache2022image, el2020fusion} and in computational pathology~\cite{nava2015classification, di2017histological, amakdouf2021artificial, el2025breast}, demonstrating their potential for discriminative image representation. However, most existing studies directly adapt image moment methodologies originally developed for natural image analysis to histopathological data. This implicit assumption overlooks the unique characteristics of WSIs, including scale variability, tissue heterogeneity, and patch-based processing, which may limit the ability of image moments to fully capture diagnostically relevant information in computational pathology applications.

In our previous study~\cite{kim2025filter}, we investigated Tchebichef moments (TMs), which belong to the class of discrete orthogonal image moments, through reconstruction analysis and redundancy evaluation. Our results revealed the presence of intra-moment redundancy in features extracted from WSIs, a behaviour that contrasts with established findings in natural image analysis, where discrete orthogonal moments are known to exhibit near-zero redundancy~\cite{qi2021, tchebichef, mukundan2001discrete}. This observation suggests that the direct adaptation of image moment methodologies to WSIs may not fully account for the unique characteristics of histopathological data. Although our previous work demonstrated the potential of TMs as informative descriptors in computational pathology, the effectiveness of these features within modern machine learning-based image analysis pipelines was not evaluated, leaving a critical gap that motivates further investigation.

This study aims to systematically investigate the applicability of TMs as feature representations for microscopy images in breast cancer histopathology. Rather than proposing a novel moment formulation, we provide a clear mathematical review of TMs and examine their behaviour within a modern computational pathology pipeline. We conduct a comparative evaluation of the classification performance of TM and quaternion TM features against deep learning-based feature representations extracted from VGG16, ResNet50, and DenseNet121. In addition, we examine whether conventional moment order selection strategies remain appropriate for WSIs, and analyse the impact of alternative order configurations on feature discriminability. Through this comprehensive evaluation, this work clarifies the practical relevance, limitations, and usage considerations of discrete orthogonal image moments in contemporary computational pathology.

\section{Tchebichef Moments}
TMs~\cite{tchebichef} belong to the class of discrete orthogonal image moments and are particularly well suited for digital image analysis, as they are defined directly in the discrete domain and do not require continuous domain approximations. This property enables numerically stable and computationally efficient feature extraction, making TMs attractive for large-scale image analysis tasks such as computational pathology. For a digital image  $ f(x,y)  $ of dimensions  $ N \times M  $, the TM coefficient  $ TM_{pq}  $ is defined as:

\begin{equation}
    TM_{pq} = \frac{1}{\rho(p,N) \, \rho(q,M)} \sum_{x=0}^{N-1} \sum_{y=0}^{M-1} t_p(x) \, t_q(y) \, f(x,y),
    \label{eq:tchebichef_moments}
\end{equation}
where $p$ and $q$ denote the orders of the Tchebichef polynomials in the $x$ and $y$ directions, respectively. Conventionally, the overall order of TMs is described by a single number $n$ when the orders $p$ and $q$ are equal, such that both $p$ and $q$ range from $1$ to $n$. This corresponds to computing all moment coefficients $TM_{pq}$ with $p, q = 1, 2, \ldots, n$, resulting in an $n \times n$ matrix of TMs. When the moment orders differ, the orders are expressed using two values, for example $5 \times 10$, indicating that $p$ ranges from $1$ to $5$ and $q$ ranges from $1$ to $10$.

The Tchebichef polynomial of order $p$ in the $x$ direction of the image, denoted as $t_p(x)$, is given by:

\begin{equation}
    t_p(x) = p! \sum_{k=0}^{p} (-1)^{p-k} \binom{N-1-k}{p-k} \binom{p+k}{p} \binom{x}{k},
    \label{eq:tchebichef_poly}
\end{equation}
and the corresponding squared norm function  $\rho(p,N)$ is defined as:

\begin{equation}
    \rho(p,N) = \sum_{x=0}^{N-1} \left[t_p(x)\right]^2.
\end{equation}
As shown in Equation~(\ref{eq:tchebichef_poly}), Tchebichef polynomials involve summations of factorial and binomial coefficient terms that grow rapidly with increasing polynomial orders $p$ and $q$. This growth can lead to numerical instability when computing high-order moments, particularly for large values of $p$ and $q$.

\subsection{Scaling of Tchebichef Polynomials}
To mitigate numerical instability during computation, Mukundan \textit{et al.}~\cite{tchebichef} proposed four scaling factors $\beta(p, N)$ for the normalisation of Tchebichef polynomials:

\begin{equation}
    \beta(p, N) = \left\{
        \begin{array}{l}
            N^p \\
            (N-1)(N-2)\cdots(N-p) \\
            \sqrt{(N^2-1^2)(N^2-2^2)\cdots(N^2-p^2)} \\
            \sqrt{\rho(p,N)}
        \end{array}
    \right. ,
\end{equation}
with $\beta = N^p$ recommended as a practical choice. These scaling factors are applied to both the polynomials and the corresponding squared norm function, enabling stable computation of TMs. The scaled polynomials $\tilde{t}_p(x)$ and the scaled squared norm $\tilde{\rho}(p, N)$ are defined as:
\begin{equation}
    \tilde{t}_p(x) = \frac{t_p(x)}{\beta(p, N)},
    \label{eq:scaled_tchebichef_poly}
\end{equation}
and
\begin{equation}
    \tilde{\rho}(p, N) = \frac{\rho(p, N)}{\beta(p, N)^2}.
    \label{eq:scaled_tchebichef_square}
\end{equation}

Using Equations~(\ref{eq:scaled_tchebichef_poly}) and~(\ref{eq:scaled_tchebichef_square}), the TM defined in Equation~(\ref{eq:tchebichef_moments}) can be rewritten in its scaled form as:

\begin{equation}
    TM_{pq} = \frac{1}{\tilde{\rho}(p,N) \, \tilde{\rho}(q,M)} \sum_{x=0}^{N-1} \sum_{y=0}^{M-1} \tilde{t}_p(x) \, \tilde{t}_q(y) \, f(x,y).
    \label{eq:scaled_tm_moments}
\end{equation}

\subsection{Recurrence Relation of Tchebichef Polynomials}
Mukundan \textit{et al.}~\cite{tchebichef} showed that the recurrence relation of Tchebichef polynomials along the order $p$ direction can be expressed as:
\[
(p+1) t_{p+1}(x)-(2p+1)(2x-N+1)t_p(x) +p(N^2 -p^2)t_{p-1}(x)=0
\]
\begin{equation}
    t_{p+1}(x) = \frac{(2p+1)(2x-N+1)t_p(x) - p(N^2 -p^2)t_{p-1}(x)}{p+1}.
\end{equation}
This formulation enables efficient computation of the polynomials using the initial conditions $t_0(x)$ and $t_1(x)$. For the scaled Tchebichef polynomials defined in Equation~(\ref{eq:scaled_tchebichef_poly}) with the scaling factor $\beta = N^p$, the recurrence relation along the order $p$ direction for $p > 1$ is given as follows:
\begin{equation}
    \tilde{t}_p(x) = \frac{(2p - 1) \tilde{t}_1(x) \tilde{t}_{p-1}(x) - (p - 1)\left(1 - \frac{(p - 1)^2}{N^2}\right) \tilde{t}_{p-2}(x)}{p},
\end{equation}
where the initial conditions are defined as:
\[
\tilde{t}_0(x) = 1 \ \ \text{and} \ \ \tilde{t}_1(x) = \frac{2x-N+1}{N},\]
and the square-norm function is defined as:
\begin{equation}
\tilde{\rho}(p,N) = \frac{N \left(1-\frac{1}{N^2}\right) \left(1-\frac{2^2}{N^2}\right) \cdots \left(1-\frac{p^2}{N^2}\right) }{2p+1}.
\label{eq:unstable_square_norm}
\end{equation}

\subsection{Image Reconstruction and Numerical Stability}
TMs and their corresponding basis polynomials can be used to reconstruct the original image as follows:
\begin{equation}
    \hat{f}(x,y) = \sum_{n=0}^{p_{\text{max}}} \sum_{m=0}^{q_{\text{max}}} T_{nm} \, \tilde{t}_n(x) \, \tilde{t}_m(y),
    \label{eq:tm_reconstruct}
\end{equation}
where $\hat{f}(x,y)$ denotes the reconstructed image, and $p_{\text{max}}$ and $q_{\text{max}}$ represent the maximum moment orders used for reconstruction. The reconstruction error $\epsilon$ is defined as:
\begin{equation}
    \epsilon = \sum_{x=0}^{N-1} \sum_{y=0}^{M-1} \left| f(x,y) - \hat{f}(x,y) \right|.
\end{equation}

In theory, $\epsilon$ approaches zero as $p_{\text{max}} \to N - 1$ and $q_{\text{max}} \to M - 1$. In practice, however, truncation errors and numerical instability arise when computing high-order polynomials~\cite{mukundan2004some}. Although Mukundan \textit{et al.}~\cite{tchebichef} proposed scaling the polynomials and moments to alleviate these effects, the scaling is applied after polynomial computation and therefore does not fully resolve numerical instability. Under this approach, the polynomials can be computed reliably only up to approximately the 50th order, beyond which numerical precision errors become dominant. Consequently, efficient and stable computation of scaled polynomials remains essential, particularly for high-resolution images or applications requiring higher-order moments. These limitations motivate the need for alternative formulations that more fundamentally address numerical stability.

\subsection{Computational Aspect of Tchebichef Polynomials}
\label{sec:tchebichef_math}
\begin{figure}[htbp]
    \centering
     \begin{subfigure}[b]{0.35\textwidth}
         \centering
         \includegraphics[width=0.9\textwidth]{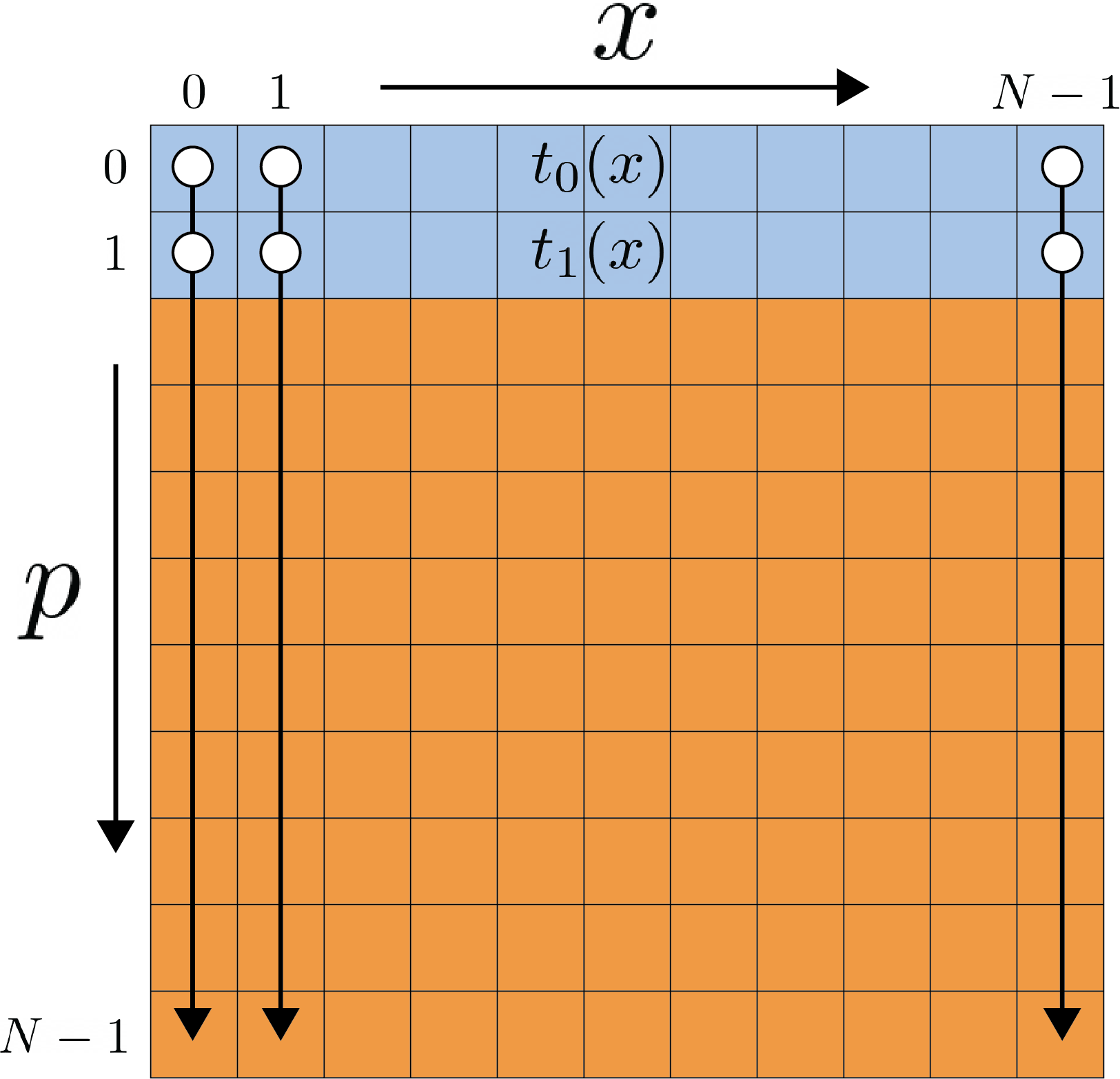}
         \caption{}
     \end{subfigure}
     \hspace{0.5cm}
     \begin{subfigure}[b]{0.35\textwidth}
         \centering
         \includegraphics[width=0.9\textwidth]{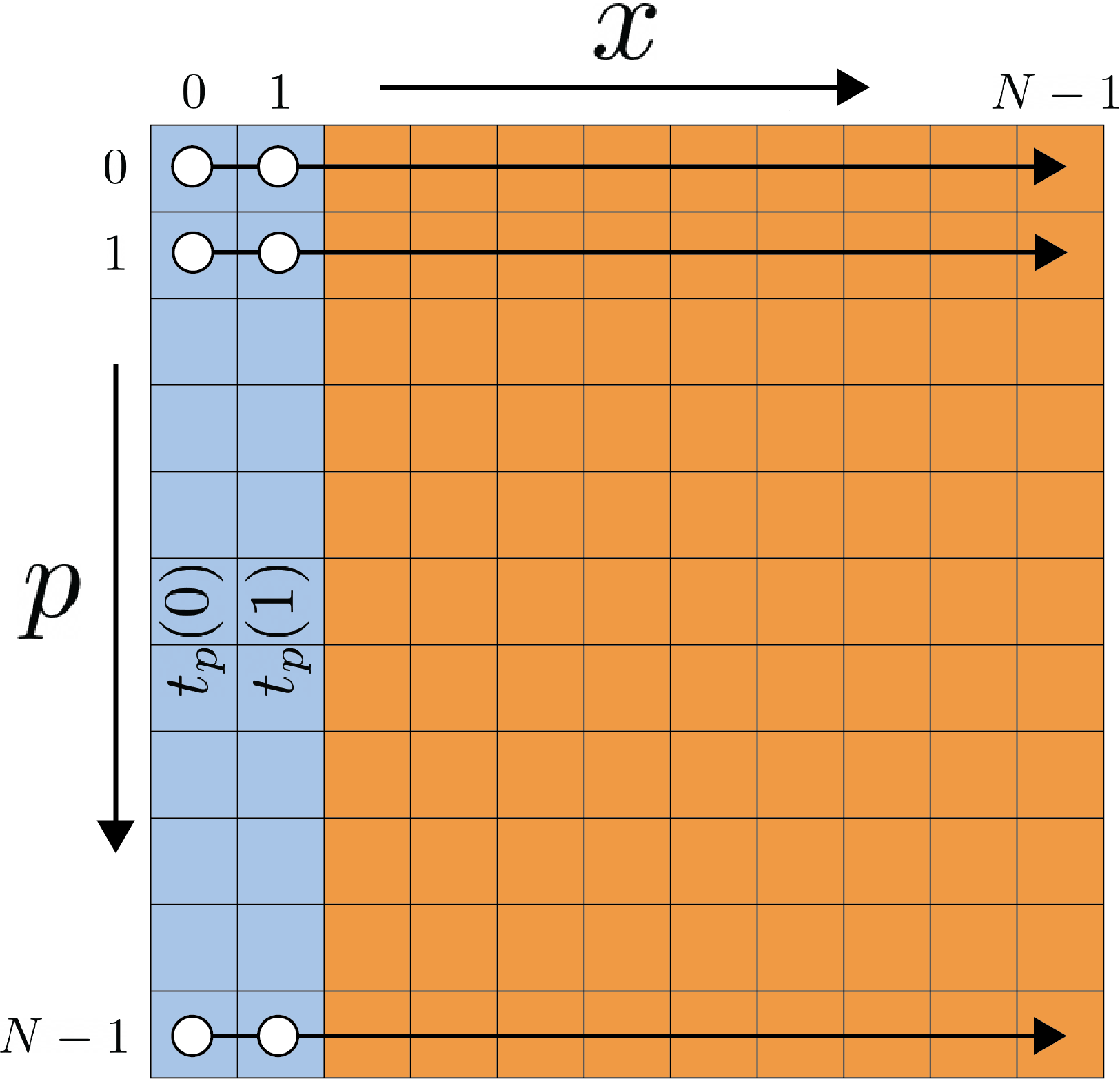}
         \caption{}
     \end{subfigure}
     
    \caption{Illustration of the computational direction in recurrence relations. Blue regions indicate initial conditions, while orange regions represent higher-order polynomials computed recursively. (a) Order-wise recurrence relation in the $p$-direction; and (b) Spatial-wise recurrence relation in the $x$-direction.}

    \label{fig:recurrence_directions}
\end{figure}

While order-wise recurrence relations are commonly used for moment computation, they are not the only available approach. Mukundan~\cite{mukundan2004some} introduced a spatial-wise recurrence relation as an alternative strategy for efficient polynomial computation. Order-wise recurrence refers to recursion along the polynomial order $p$, where higher order polynomials are computed from lower order polynomials. In contrast, spatial-wise recurrence refers to recursion along the spatial variable $x$, where polynomial values at a given spatial location are computed based on values at previous locations. Figure~\ref{fig:recurrence_directions} illustrates the computational directions associated with each recurrence strategy.

In 2004, Mukundan~\cite{mukundan2004some} noted that the previously proposed scaling factor $\beta = N^p$ becomes unstable when computing moments for large images. Specifically, the scaled squared norm function, given in Equation~(\ref{eq:unstable_square_norm}), tends to zero as $p \to N$, i.e.,
\[
\lim_{p \to N} \tilde{\rho}(p, N) = 0.
\]
This results in vanishing normalisation constants, which in turn lead to numerical instability in the computation of the moment coefficients defined in Equation~(\ref{eq:scaled_tm_moments}), as the denominator approaches zero and $TM_{pq} \to \infty$.

To mitigate this numerical instability, an alternative scaling factor was proposed:
\begin{equation}
    \beta(p,N) = \sqrt{\frac{N(N^2-1)(N^2-2^2) \cdots (N^2-p^2)}{2p+1}}.
\end{equation}
By applying the proposed scaling factor, a new recurrence relation can be defined along the order $p$ direction for $p > 1$ as follows:
\begin{equation}
\begin{aligned}
\tilde{t}_p(x)
&= \frac{2x}{p}\sqrt{\frac{4p^2-1}{N^2-p^2}}\,
   \tilde{t}_{p-1}(x) + \frac{1-N}{p}\sqrt{\frac{4p^2-1}{N^2-p^2}}\,
   \tilde{t}_{p-1}(x) \\[0.5ex]
&\quad - \frac{p-1}{p}
   \sqrt{\frac{2p+1}{2p-3}}
   \sqrt{\frac{N^2-(p-1)^2}{N^2-p^2}}\,
   \tilde{t}_{p-2}(x),
\end{aligned}
\label{eq:scaled_rec_relation_stable}
\end{equation}

where the initial conditions are defined as:
\begin{equation}
\tilde{t}_0(x) = \frac{1}{\sqrt{N}} \ \ \text{and} \ \ \tilde{t}_1(x) = (2x-N+1) \sqrt{\frac{3}{N(N^2-1)}},
\label{eq:initial_condition}
\end{equation}
and the square-norm function becomes one:
\[
\tilde{\rho}(p,N) = \sum_{x=0}^{N-1} \left[\tilde{t}_p(x)\right]^2 = 1.
\]
Thus, the moment equation defined in Equation~(\ref{eq:scaled_tm_moments}) can be simplified as:
\begin{equation}
    TM_{pq} = \sum_{x=0}^{N-1} \sum_{y=0}^{M-1} \tilde{t}_p(x) \, \tilde{t}_q(y) \, f(x,y).
    \label{eq:tm_stable_one}
\end{equation}
This formulation holds specifically for methods that employ scaled orthonormal polynomials.

In addition, Mukundan~\cite{mukundan2004some} derived a spatial-wise recurrence relation for Tchebichef polynomials along the spatial variable $x$, applicable for $x > 1$. This formulation is particularly useful for generating polynomial values at different spatial positions for a fixed order $p$, enabling efficient column-wise computation:
\begin{equation}
\begin{aligned}
\tilde{t}_p(x)
&= \frac{-p(p+1)-(2x-1)(x-N-1)-x}{x(N-x)}\,
   \tilde{t}_p(x-1) \\[0.5ex]
&\quad + \frac{(x-1)(x-N-1)}{x(N-x)}\,
   \tilde{t}_p(x-2),
\end{aligned}
\end{equation}
where the initial conditions are defined as follows:
\[
\tilde{t}_0(0) = \frac{1}{\sqrt{N}}, \ \ \tilde{t}_p(0) = -\sqrt{\frac{N-p}{N+p}}\sqrt{\frac{2p+1}{2p-1}} \tilde{t}_{p-1}(0), \] 
\[ \text{and} \ \tilde{t}_p(1) = \left[ 1 + \frac{p(1+p)}{1-N} \right] \tilde{t}_p(0).
\]
This spatial domain recurrence complements the order-wise recurrence defined in Equation~(\ref{eq:scaled_rec_relation_stable}), providing a dual strategy for efficient and stable computation of scaled Tchebichef polynomials across both polynomial orders and spatial locations. Using the proposed scaling factor, polynomials and moment coefficients were successfully computed for images of size $200 \times 200$, demonstrating improved numerical stability compared to the scaling factor originally proposed by Mukundan \textit{et al.}~\cite{tchebichef}.

In 2010, Zhu \textit{et al.}~\cite{zhu2010general} proposed a unified general formulation for computing discrete orthogonal polynomials using a finite difference approach, in which the Tchebichef polynomials were defined as:
\begin{equation}
    x(N - x) \Delta \nabla \tilde{t}_p(x) + (N - 1 - 2x)\Delta \tilde{t}_p(x) + n(n + 1)\tilde{t}_p(x) = 0,
    \label{eq:zhu_finite}
\end{equation}
where $\Delta$ and $\nabla$ denote the forward and backward finite difference operators, respectively. By rearranging Equation~(\ref{eq:zhu_finite}), the order-wise recurrence relation can be expressed as:
\begin{equation}
\begin{aligned}
\frac{n}{2(n-1)}\tilde{t}_p(x)
&= \left( x - \frac{N-1}{2} \right)
\sqrt{\frac{2n+1}{(N^2-n^2)(2n-1)}}\,
\tilde{t}_{p-1}(x) \\[0.5ex]
&\quad - \frac{(n-1)\bigl[N^2-(n-1)^2\bigr]}{2(2n-1)} \\[0.5ex]
&\qquad\qquad
\sqrt{\frac{2n+1}{(N^2-n^2)\bigl[N^2-(n-1)^2\bigr](2n-3)}}.
\end{aligned}
\label{eq:zhu_order_recurrence}
\end{equation}
By rearranging Equation~(\ref{eq:zhu_order_recurrence}), the order-wise recurrence relation can be expressed as:
\begin{equation}
\begin{aligned}
\tilde{t}_p(x)
&= \frac{\sqrt{w(x)}}{\sigma(x-1)+\tau(x-1)} \\[0.5ex]
&\quad \times \Biggl[
   \frac{2\sigma(x-1)+\tau(x-1)-\lambda_n}{\sqrt{w(x-1)}}\,
   \tilde{t}_p(x-1) - \frac{\sigma(x-1)}{\sqrt{w(x-2)}}\,
     \tilde{t}_p(x-2)
\Biggr],
\end{aligned}
\end{equation}
where
\[
\sigma(x) = x(N-x), \ \ \tau(x) = N- 1-2x, \ \
\text{and} \ \ w(x) = \frac{(N-x-1)! \times x!}{(N-1)!}.
\]
Both the proposed recurrence relations for order-wise and spatial-wise computation achieved improved numerical stability for images of size $256 \times 256$ compared to the computation of Tchebichef polynomials presented by Mukundan~\cite{mukundan2004some}.

In 2018, Camacho-Bello and Rivera-Lopez~\cite{algorithm} simplified the order-wise recurrence relation proposed by Zhu \textit{et al.}~\cite{zhu2010general}. The simplified order-wise recurrence relation is given as:
\begin{equation}
\begin{aligned}
p \sqrt{\frac{N^2-p^2}{(2n+1)(2n-1)}}\,\tilde{t}_p(x)
&= (2x-N+1)\,\tilde{t}_{p-1}(x) \\
&\quad - (p-1)\sqrt{\frac{N^2-(p-1)^2}{(2n-1)(2n-3)}}\,
\tilde{t}_{p-2}(x),
\end{aligned}
\label{eq:Camacho}
\end{equation}
where the initial conditions are defined in Equation~(\ref{eq:initial_condition}). In addition, to ensure numerical stability and orthogonality when computing high-order polynomials, the authors applied the Gram–Schmidt orthonormalisation process, achieving stable results for images with resolutions of up to $6000 \times 6000$.

In 2022, Abdulhussain \textit{et al.}~\cite{abdulhussain2022fast} proposed an algorithm for the fast computation of high-order Tchebichef polynomials. This method builds upon their earlier work~\cite{abdulhussain2017computational}, which introduced a three-term recurrence algorithm that combines order-wise and spatial-wise recurrence relations to achieve numerically stable computation of high-order polynomials. The algorithm computes the polynomials as follows:
\begin{align}
&\text{For } 1 \le p \le \frac{N}{4}-1:
\notag\\
&\quad
\tilde{t}_p(0)
= -\sqrt{\frac{N-p}{N+p}}
  \sqrt{\frac{2p+1}{2p-1}}
  \tilde{t}_{p-1}(0),
\notag\\
&\quad
\tilde{t}_p(1)
= \left(1+\frac{p(p+1)}{1-N}\right)
  \tilde{t}_p(0),
\notag\displaybreak[3]\\[1ex]
&\text{For } 0 \le p \le \frac{N}{4}-1
\text{ and }
2 \le x \le \frac{N}{2}-1:
\notag\\
&\quad
\tilde{t}_p(x)
= \frac{-p(p+1)-(2x-1)(x-N-1)-x}
       {x(N-x)}
  \tilde{t}_p(x-1)
\notag\\
&\qquad
+ \frac{(x-1)(x-N-1)}{x(N-x)}
  \tilde{t}_p(x-2),
\notag\displaybreak[3]\\[1ex]
&\text{For } \frac{N}{4} \le p \le N-1
\text{ and }
x_c(p) \le x \le \frac{N}{2}-1:
\notag\\
&\quad
p\sqrt{\frac{N^2-p^2}{(2n+1)(2n-1)}}
\tilde{t}_p(x)
\notag\\
&\qquad
= (2x-N+1)\tilde{t}_{p-1}(x)
\notag\\
&\qquad
- (p-1)
\sqrt{\frac{N^2-(p-1)^2}{(2n-1)(2n-3)}}
\tilde{t}_{p-2}(x),
\notag\displaybreak[3]\\[1ex]
&\text{For } \frac{N}{4} \le p \le N-1
\text{ and }
L \le x < x_c(p):
\notag\\
&\quad
\tilde{t}_p(x-2)
= \frac{x(N-x)}{(x-1)(x-N-1)}
\Biggl[
\tilde{t}_p(x)
\notag\\
&\qquad
- \frac{-p(p+1)-(2x-1)(x-N-1)-x}
       {x(N-x)}
\tilde{t}_p(x-1)
\Biggr],
\notag\displaybreak[3]\\[1ex]
&\text{For } 0 \le p \le N-1
\text{ and }
\frac{N}{2} \le x \le N-1:
\notag\\
&\quad
\tilde{t}_p(N-1-x)
= (-1)^p \tilde{t}_p(x).
\label{eq:tchebichef_recurrence}
\end{align}
where the boundary $L$ is dynamically defined by the condition $|\tilde{t}_p(x-1)| < |\tilde{t}_p(x)|$. For $0 \le x < L$, the Tchebichef polynomials are set to zero. The proposed algorithm successfully computed polynomials and moment coefficients for images with sizes of up to $8000 \times 8000$ with minimal numerical error; however, the increased algorithmic complexity introduces practical challenges for implementation.

\subsection{Quaternion Tchebichef Moments}
The TMs defined in Equation~(\ref{eq:tchebichef_moments}) were originally proposed for single-channel images, such as binary or greyscale images, where the intensity function $f(x, y) \in \mathbb{R}^{N \times M}$. This formulation reduces computational cost and is generally sufficient for applications including shape analysis, watermarking, texture classification, and image retrieval, where greyscale representations adequately capture the relevant image characteristics~\cite{shivaleelacomposite, bourzik2023comparative, barczak2019assessment, wu2016computing}. 

However, colour information plays a critical role in the analysis of histological slides, and converting WSIs to greyscale can result in significant information loss, potentially affecting diagnostic performance~\cite{hoque2024stain}. Consequently, incorporating colour information into the computation of TMs is necessary to preserve diagnostically relevant features in computational pathology applications.

The most straightforward approach for incorporating colour information is to compute TMs independently for each colour channel of a red, green, and blue (RGB) image:
\[
f(x,y) = \{ f_{\text{R}}(x,y), f_{\text{G}}(x,y), f_{\text{B}}(x,y) \}
\Rightarrow 
\{ TM_{\text{R}}, TM_{\text{G}}, TM_{\text{B}} \},
\]
where $TM_{\text{R}}$, $TM_{\text{G}}$, and $TM_{\text{B}}$ denote the TMs computed from the corresponding RGB colour channels. While channel-wise TMs provide a straightforward means of incorporating colour information, each channel is treated independently, limiting the ability to capture inter-channel dependencies. To address this limitation, Zhu \textit{et al.}~\cite{zhu2014quaternion} proposed a variant of TMs, referred to as quaternion Tchebichef moments (QTMs), which enable efficient encoding of semantic information from RGB images.

QTMs incorporate quaternion algebra to inherently model correlations between different colour channels. To compute quaternion moments, a square RGB image $f(x, y) \in \mathbb{R}^{3 \times N \times N}$ is first projected into a quaternion-valued representation as follows:
\begin{equation}
    f(x, y) = f_{\text{R}}(x, y) \mathbi{i} + f_{\text{G}}(x, y) \mathbi{j} + f_{\text{B}}(x, y) \mathbi{k}.
    \label{eq:qtm_colour}
\end{equation}
Using this representation, the QTMs are defined as:
\begin{equation}
    QTM_{pq} =  \sum_{x=0}^{N-1} \sum_{y=0}^{N-1} \left[ f_{\text{R}}(x,y) \mathbi{i} + f_{\text{G}}(x,y) \mathbi{j} + f_{\text{B}}(x,y) \mathbi{k} \right] \tilde{t}_p(x)\tilde{t}_q(y) (-\mu),
    \label{eq:qtm_skeleton}
\end{equation}
where $\mu$ denotes the quaternion root. The authors proposed using a quaternion root of $-1$, which defines $\mu$ as:
\begin{equation}
    \mu = \frac{\mathbi{i} + \mathbi{j} + \mathbi{k}}{\sqrt{3}}.
    \label{eq:qsrt}
\end{equation}
This aligns with the grey axis of the RGB colour space, where $R = G = B$. Substituting Equation~(\ref{eq:qsrt}) into Equation~(\ref{eq:qtm_skeleton}), the moments can be expanded as:
\begin{equation}
\begin{aligned}
QTM_{pq}
&= - \sum_{x=0}^{N-1} \sum_{y=0}^{N-1}
\frac{\bigl(
  f_{\mathrm{R}}(x,y)\,\mathbi{i}
+ f_{\mathrm{G}}(x,y)\,\mathbi{j}
+ f_{\mathrm{B}}(x,y)\,\mathbi{k}
\bigr)
\tilde{t}_p(x)\tilde{t}_q(y)
(\mathbi{i}+\mathbi{j}+\mathbi{k})}{\sqrt{3}}
\\[0.5ex]
&= \frac{1}{\sqrt{3}}
\Biggl[
\sum_{x=0}^{N-1} \sum_{y=0}^{N-1}
\bigl(
  f_{\mathrm{R}}(x,y)
+ f_{\mathrm{G}}(x,y)
+ f_{\mathrm{B}}(x,y)
\bigr)
\tilde{t}_p(x)\tilde{t}_q(y)
\Biggr]
\\[0.5ex]
&\quad
- \mathbi{i}\,\frac{1}{\sqrt{3}}
\Biggl[
\sum_{x=0}^{N-1} \sum_{y=0}^{N-1}
\bigl(
  f_{\mathrm{G}}(x,y)
- f_{\mathrm{B}}(x,y)
\bigr)
\tilde{t}_p(x)\tilde{t}_q(y)
\Biggr]
\\[0.5ex]
&\quad
- \mathbi{j}\,\frac{1}{\sqrt{3}}
\Biggl[
\sum_{x=0}^{N-1} \sum_{y=0}^{N-1}
\bigl(
  f_{\mathrm{B}}(x,y)
- f_{\mathrm{R}}(x,y)
\bigr)
\tilde{t}_p(x)\tilde{t}_q(y)
\Biggr]
\\[0.5ex]
&\quad
- \mathbi{k}\,\frac{1}{\sqrt{3}}
\Biggl[
\sum_{x=0}^{N-1} \sum_{y=0}^{N-1}
\bigl(
  f_{\mathrm{R}}(x,y)
- f_{\mathrm{G}}(x,y)
\bigr)
\tilde{t}_p(x)\tilde{t}_q(y)
\Biggr]
\\[1ex]
&= A_0 + \mathbi{i}A_1 + \mathbi{j}A_2 + \mathbi{k}A_3,
\end{aligned}
\label{eq:qtm}
\end{equation}
where
\[
A_0 = \frac{1}{\sqrt{3}}\left[ TM_{\text{R}} + TM_{\text{G}} + TM_{\text{B}} \right], \ \
A_1 = - \frac{1}{\sqrt{3}} \left[ TM_{\text{G}} - TM_{\text{B}} \right], 
\]
\[
A_2 = - \frac{1}{\sqrt{3}} \left[ TM_{\text{B}} - TM_{\text{R}} \right], \ \ \text{and} \ \
A_3 = - \frac{1}{\sqrt{3}} \left[ TM_{\text{R}} - TM_{\text{G}} \right].
\]
QTMs compute TMs separately for each RGB colour channel and combine them into a unified quaternion representation, thereby preserving both spatial and colour information. In matrix form, the complete set of quaternion moment coefficients can be represented as $QTM \in \mathbb{R}^{4 \times N \times N}$, where the first dimension corresponds to the four quaternion basis components.

The inverse uses right multiplication by $\mu$, since $\mu^2=-1$. For the orthonormal basis, the reconstructed quaternion image is
\begin{equation}
\hat f(x,y)=\sum_{p=0}^{N-1}\sum_{q=0}^{N-1} QTM_{pq}\,\tilde t_p(x)\tilde t_q(y)\,\mu.
\end{equation}
Writing $B_j(x,y)=ITM(A_j)(x,y)$, where $ITM$ is the inverse transform in Equation~(\ref{eq:tm_reconstruct}), gives
\[
\begin{aligned}
a_0&=-(B_1+B_2+B_3)/\sqrt{3},\\
a_1&=(B_0+B_2-B_3)/\sqrt{3},\\
a_2&=(B_0+B_3-B_1)/\sqrt{3},\\
a_3&=(B_0+B_1-B_2)/\sqrt{3}.
\end{aligned}
\]
The reconstructed RGB channels are $a_1,a_2,a_3$; the scalar component vanishes for the complete transform of a pure quaternion image.

\subsection{Moment Invariants}
Image moments are effective at capturing semantic information from images; however, their raw values are often sensitive to geometric transformations such as translation, rotation, and scaling~\cite{papakostas2014over}. This sensitivity introduces limitations in pattern recognition and object detection tasks, where objects may appear at different positions, orientations, or scales. These challenges can be addressed through the use of moment invariants, which are metamathematical descriptors derived from image moments that remain unchanged under specific geometric transformations~\cite{nasrudin2021moment}. By preserving the semantic information associated with an object’s shape while eliminating the effects of spatial variation, moment invariants enable more robust and consistent feature representation across diverse imaging conditions.

To employ moment invariants for object detection, the object of interest must first be segmented from the image. Once isolated, spatial, central, and normalised central moments can be computed, from which the corresponding invariants are derived. These invariants can then be used to assess whether different images share similar mathematical descriptors, enabling shape-based matching or pattern recognition. While moment invariants are beyond the scope of this study, a brief overview of the underlying theory is provided in this subsection for completeness.

\subsubsection{Traditional Moment Invariants}
In 1962, Hu~\cite{hu1962visual} introduced seven moment invariants that describe image features invariant to translation, rotation, and scaling. These invariants were derived from the central moments of an image $f(x, y) \in \mathbb{R}^{N \times M}$, which are defined as:
\[
\mu_{pq} = \sum_{x=0}^{N-1} \sum_{y=0}^{M-1} (x - \bar{x})^p (y - \bar{y})^q f(x,y),
\]
where $\bar{x}$ and $\bar{y}$ denote the centroid coordinates:
\[
\bar{x} = \frac{m_{10}}{m_{00}} \quad \text{and} \quad \bar{y} = \frac{m_{01}}{m_{00}}.
\]
Here, $m_{pq}$ denotes the raw moment of order $p \times q$, computed as:
\[
m_{pq} = \sum_{x=0}^{N-1} \sum_{y=0}^{M-1} x^p y^q f(x,y).
\]

To achieve scale invariance, the central moments are normalised as follows:
\[
\eta_{pq} = \frac{\mu_{pq}}{\mu_{00}^{1 + \frac{p + q}{2}}} \ ,
\]
where $\eta_{pq}$ are the normalised central moments.

Using these, Hu~\cite{hu1962visual} derived a set of seven moment invariants $\phi$, given by:
\[
\phi = [\phi_1, \phi_2, \phi_3, \phi_4, \phi_5, \phi_6, \phi_7],
\]
where
\begin{align}
    \phi_1 &= \eta_{20} + \eta_{02} \notag \\
    \phi_2 &= (\eta_{20} - \eta_{02})^2 + 4\eta_{11}^2 \notag \\
    \phi_3 &= (\eta_{30} - 3\eta_{12})^2 + (3\eta_{21} - \eta_{03})^2 \notag \\
    \phi_4 &= (\eta_{30} + \eta_{12})^2 + (\eta_{21} + \eta_{03})^2 \notag \\
    \phi_5 &= (\eta_{30} - 3\eta_{12})(\eta_{30} + \eta_{12})[(\eta_{30} + \eta_{12})^2 - 3(\eta_{21} + \eta_{03})^2] \notag \\
    &\quad + (3\eta_{21} - \eta_{03})(\eta_{21} + \eta_{03})[3(\eta_{30} + \eta_{12})^2 - (\eta_{21} + \eta_{03})^2] \notag \\
    \phi_6 &= (\eta_{20} - \eta_{02})[(\eta_{30} + \eta_{12})^2 - (\eta_{21} + \eta_{03})^2] \notag \\
    &\quad + 4\eta_{11}(\eta_{30} + \eta_{12})(\eta_{21} + \eta_{03}) \notag \\
    \phi_7 &= (3\eta_{21} - \eta_{03})(\eta_{30} + \eta_{12})[(\eta_{30} + \eta_{12})^2 - 3(\eta_{21} + \eta_{03})^2] \notag \\
    &\quad - (\eta_{30} - 3\eta_{12})(\eta_{21} + \eta_{03})[3(\eta_{30} + \eta_{12})^2 - (\eta_{21} + \eta_{03})^2]. \notag
\end{align}
These seven mathematical descriptors are used to detect and describe features in images, enabling tasks such as object and pattern recognition.

\subsubsection{Tchebichef Moment Invariants}
Similar to the Hu moment invariants~\cite{hu1962visual}, translation- and scale-invariant descriptors can also be derived using Tchebichef moments. Zhu \textit{et al.}~\cite{zhu2007translation} proposed mathematical formulations to achieve translation and scale invariance based on TMs. The translation-invariant TMs are defined as
\[
T_{pq} = \sum_{x=0}^{N-1} \sum_{y=0}^{M-1} \tilde{t}_p(x-\bar{x}) \tilde{t}_q(y-\bar{y}) f(x,y),
\]
where $\bar{x}$ and $\bar{y}$ denote the centroid coordinates of the image. Scale-invariant TMs are given by
\[
T_{pq} = ab \sum_{x=0}^{N-1} \sum_{y=0}^{M-1} \tilde{t}_p(ax) \tilde{t}_q(by) f(x,y),
\]
where $a$ and $b$ represent the scaling factors in the $x$- and $y$-directions, respectively. These invariant formulations were later refined by Pee \textit{et al.}~\cite{pee2017numerically}, who proposed numerically stable and computationally efficient computation strategies. In addition, Zhu \textit{et al.}~\cite{zhu2014quaternion} extended these formulations to derive translation- and scale-invariant QTMs.

Rotational invariance for TMs can be achieved through the use of radial TMs~\cite{mukundan2005radial}. This approach involves transforming the image into the polar coordinate domain, which inherently sacrifices the orthogonality property of the original Cartesian Tchebichef polynomials. In the polar formulation, the radial coordinate is defined as $r \in \left[0, \frac{N}{2}\right]$, and the angular coordinate $\theta$ is discretised as
\[
\theta_k = \frac{2\pi k}{n}, \quad k = 0, 1, \ldots, n-1.
\]
The radial TMs of order $p \times q$ are then defined as:
\[
S_{pq} = \frac{1}{n\,\rho(p,q)} \sum_{r=0}^{m-1} \sum_{k=0}^{n-1} t_{p,m}(r) \, e^{-j \frac{2\pi q k}{n}} \, f(r,\theta_k),
\]
where $\rho(p,q)$ denotes a normalisation factor.

\section{Materials and Methodology}

\subsection{BACH 2018 Dataset}
A single-dataset experimental design was adopted, as the primary objective of this study is not to evaluate model generalisability across unseen cohorts, but rather to systematically assess the effectiveness of TMs and their robustness to noise and artefacts in WSIs. The Breast Cancer Histology (BACH) dataset from the 2018 International Conference on Image Analysis and Recognition challenge~\cite{aresta2019bach} was selected due to its established quality, consistency, and widespread use as a benchmark in computational pathology. This choice enables the investigation to focus on the intrinsic representational capacity of TMs without confounding effects arising from inter-dataset variability, dataset-specific artefacts, or annotation inconsistencies.

The dataset comprises 400 haematoxylin and eosin (H\&E)-stained breast histology microscopy images, evenly distributed across four diagnostic categories: normal, benign, \textit{in situ} carcinoma, and invasive carcinoma, with 100 images per class. The tissue samples are provided as 8-bit RGB TIFF images with a spatial resolution of 0.42~$\mu$m per pixel and an image size of $2048 \times 1536$ pixels.

To simplify the classification task and align with the primary clinical objective in computational pathology, the dataset was restructured into two categories: malignant and non-malignant tissue. The \textit{in situ} and invasive carcinoma classes were grouped as malignant, while the normal and benign classes were grouped as non-malignant. The dataset was randomly partitioned into training and testing sets using an 80:20 split. No data augmentation techniques were applied during training, as the focus of this study is on evaluating the discriminative capability and robustness of the feature representations rather than maximising classification performance.

\subsubsection{Noise and Artefact Augmentation}
\label{sec:Noise and Artefact Augmentation}
To further investigate the robustness of the feature extractors, commonly occurring noise and artefacts were artificially introduced into the test dataset. Brixtel \textit{et al.}~\cite{brixtel2022whole} noted that Gaussian noise is frequently applied as a data augmentation technique in whole-slide image analysis and identified several prevalent artefacts in WSIs, including tissue folding, air bubbles, out-of-focus regions, and compression artefacts. Tissue folding, air bubbles, and defocused regions typically result in blurred or occluded areas within WSIs, adversely affecting both manual and automated analysis.

Due to the absence of publicly available datasets containing annotated noise and artefacts suitable for the classification task addressed in this study, a synthetic degraded test dataset was constructed through controlled data augmentation. This approach enables systematic simulation of common noise and artefacts while preserving correspondence with the original clean test data, allowing a rigorous and reproducible assessment of feature extractor robustness under degraded imaging conditions.

\begin{figure}[htbp]
    \centering
    \begin{subfigure}[b]{0.7\textwidth}
         \centering
         \includegraphics[width=\textwidth]{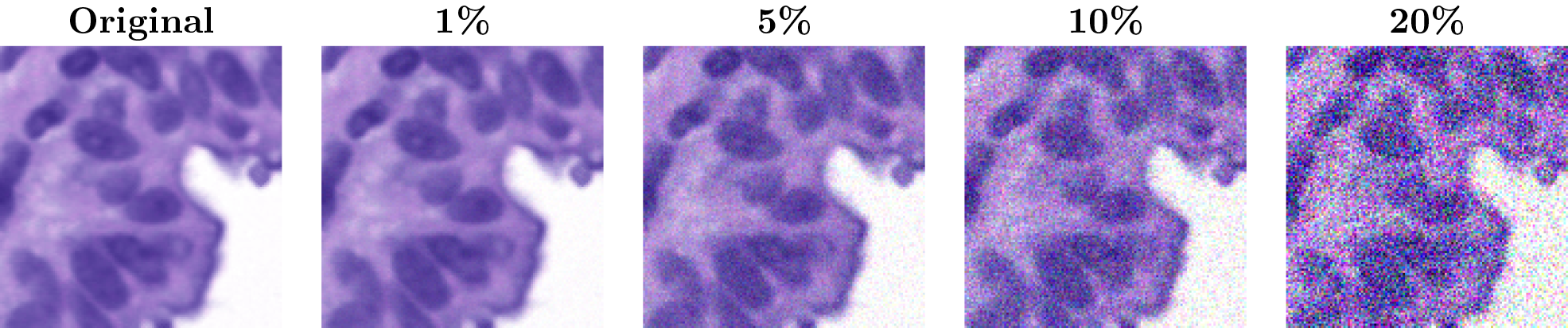}
         \caption{}
         \label{fig:noise_1}
     \end{subfigure}
     \begin{subfigure}[b]{0.7\textwidth}
         \centering
         \includegraphics[width=\textwidth]{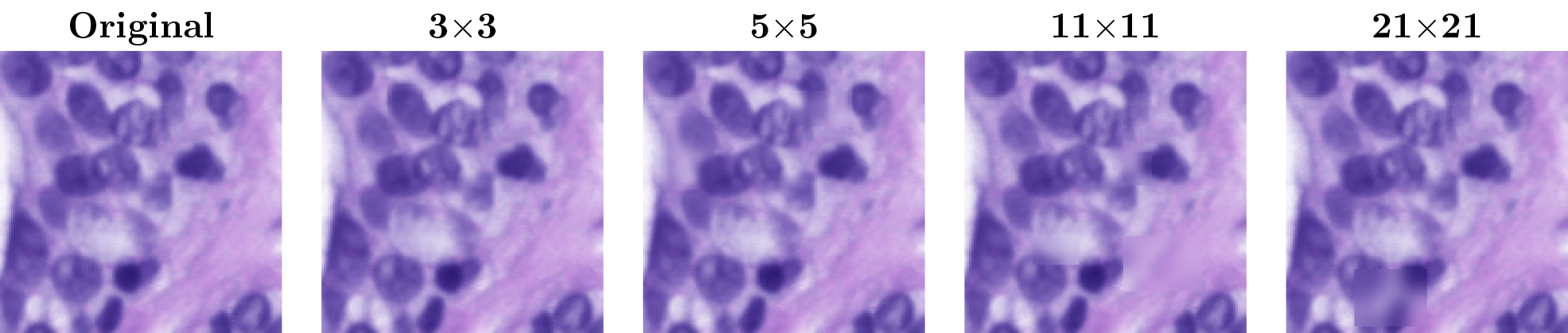}
         \caption{}
         \label{fig:noise_2}
     \end{subfigure}
     \begin{subfigure}[b]{0.7\textwidth}
         \centering
         \includegraphics[width=\textwidth]{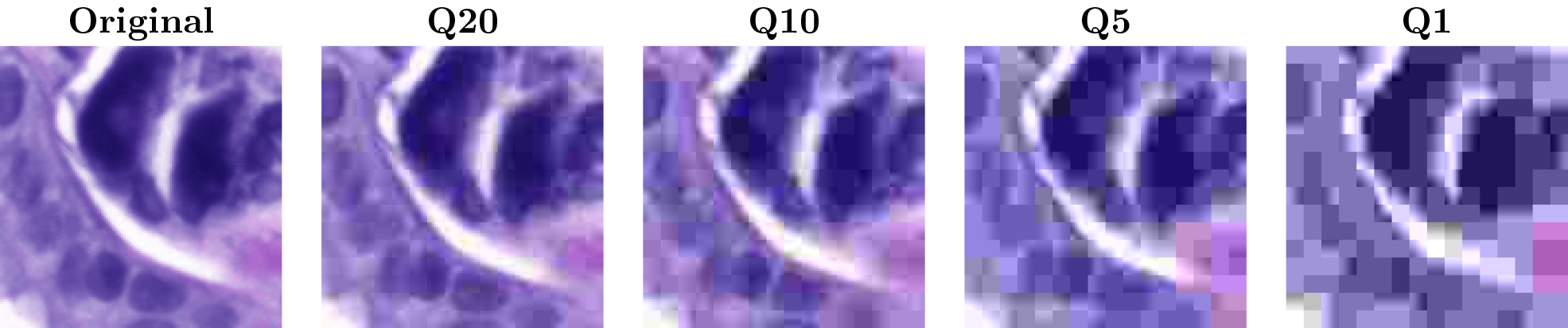}
         \caption{}
     \end{subfigure}
    \caption{Examples of artificially introduced noise and artefacts applied to histopathology image patches. The left column shows the original, noise-free patches, while the right column presents the corresponding augmented patches. (a) Additive Gaussian noise at varying intensity levels; (b) Gaussian blur applied with different kernel sizes to simulate defocus-related artefacts; (c) Compression artefacts introduced through JPEG compression at varying quality levels.}
    \label{fig:noise}
\end{figure}

The augmented dataset maintains a one-to-one correspondence with the original clean test set, facilitating controlled comparisons. To simulate commonly observed degradations in histo-pathological imaging, three types of noise and artefacts were introduced:

\begin{itemize}
    \item \textbf{Gaussian noise:} Additive Gaussian noise was applied to all three RGB channels of the extracted histopathology image patches, with noise levels ranging from 1\% to 20\%;
    
    \item \textbf{Blurring artefacts:} To emulate artefacts arising from tissue folding, air bubbles, and out-of-focus regions, Gaussian blur was randomly applied to a variable number (between 0 and 3) of small rectangular regions within each patch. Different kernel sizes were used to simulate varying degrees of blur severity;
    
    \item \textbf{Compression artefacts:} JPEG compression was applied to the extracted patches using quality levels ranging from 20 to 1, simulating artefacts introduced during storage or transmission of WSIs.
\end{itemize}
Examples of the introduced noise and artefacts are shown in Fig.~\ref{fig:noise}, where the original, noise-free patch is presented on the left and the corresponding degraded patches are shown on the right. While these artefacts are synthetically generated and may, in some cases, be more severe than those typically encountered in curated datasets, they provide a stress-test scenario for evaluating the robustness of the proposed feature representations.

\subsubsection{Stain Normalisation}
One of the main challenges in computational pathology is the presence of staining variability in WSIs, which complicates image analysis and can adversely affect downstream model performance. Such variability arises from differences in staining protocols across institutions, as well as from variations in slide preparation and scanning conditions. To mitigate these effects, stain normalisation is commonly employed as a preprocessing step in computational pathology~\cite{hoque2024stain}. 

In this study, stain normalisation was performed using the method proposed by Vahadane \textit{et al.}~\cite{vahadane2016structure}. This approach addresses stain variability by normalising each microscopy image to a selected target stain. Specifically, images are first converted into optical density space, after which non-negative matrix factorisation is applied to decompose the image into stain colour bases (haematoxylin and eosin) and their corresponding concentration maps. These concentration maps are subsequently standardised with respect to those of the target image, ensuring consistent stain appearance across images.

\begin{figure}[htbp]
    \centering
    \includegraphics[width=0.9\textwidth]{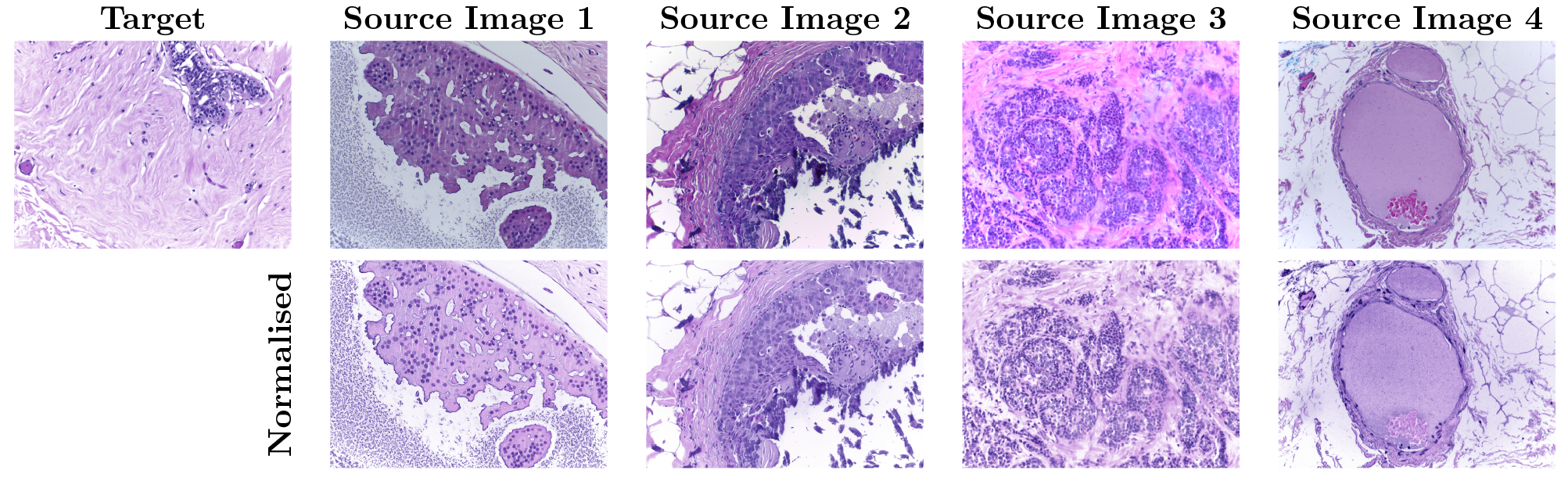}
    \caption{Examples of stain normalisation results. The target image is shown on the left, original source images are shown in the top row, and the corresponding stain-normalised images are shown in the bottom row.}
    \label{fig:stain_norm_results}
\end{figure}

This technique is widely adopted in machine learning and deep learning workflows due to its ability to preserve tissue structural information, which is critical for reliable feature extraction and classification. In this study, the image with the identifier \textit{b001} was randomly selected as the reference target for stain normalisation. The entire dataset was then normalised to this target using StainTools (version 2.1.2)~\cite{staintools}, a publicly available open-source Python library. Figure~\ref{fig:stain_norm_results} illustrates representative examples of the stain normalisation results in comparison to the selected target image. This preprocessing step ensures consistency across samples and supports reliable patch extraction and subsequent analysis.

\subsection{Multiple Instance Learning Overview}
\begin{figure}[htbp]
    \centering
    \includegraphics[width=0.8\textwidth]{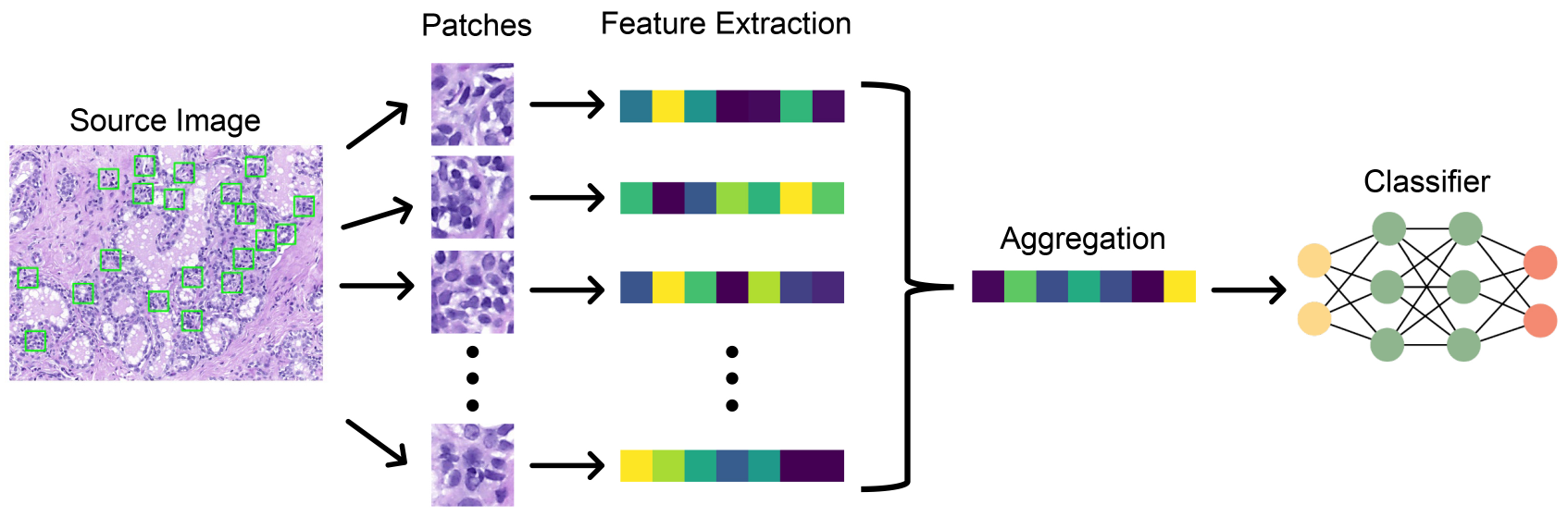}
    \caption{Overview of the MIL pipeline.}
    \label{fig:mil}
\end{figure}

A comparative study was conducted to evaluate the effectiveness of TMs against deep feature representations for breast cancer classification. To address the large spatial dimensions of the microscopy images, a multiple instance learning (MIL) framework, illustrated in Fig.~\ref{fig:mil}, was adopted. MIL is a weakly supervised learning paradigm that is widely used in computational pathology, in which each microscopy image is represented as a bag of image patches, and a single image-level label is assigned to the entire bag.

Under the standard MIL assumption, an image is considered malignant if at least one of its constituent patches contains malignant features, and non-malignant if all patches are free from malignant biomarkers. Although this assumption introduces limitations, particularly with respect to holistic image-level interpretation, such limitations have been previously discussed in the literature~\cite{eth_phd}. As the primary objective of this study is to evaluate and compare feature representations rather than to optimise end-to-end image-level reasoning, the inherent interpretability limitations of the MIL framework were not further addressed.

Features were extracted from image patches using TMs, QTMs, and deep feature representations obtained from VGG16, ResNet, and DenseNet architectures. These convolutional neural network models were selected as feature extractors due to their widespread adoption and demonstrated effectiveness in breast cancer classification using histopathological images~\cite{pan2022review, bagchi2022multi}, including their use in submissions to the BACH 2018 challenge~\cite{aresta2019bach}. 

The extracted patch-level features were aggregated at the slide level and used as input to three different classifiers in order to systematically evaluate and compare the discriminative performance of each feature type. The machine learning models were trained and evaluated under identical experimental conditions, enabling a quantitative comparison between TM-based features and deep learning-based feature representations. The MIL pipeline was implemented in Python (version 3.13.2) and executed on a workstation equipped with an Intel\textsuperscript{\textregistered} Core™ Ultra 9 288V processor (3.30~GHz; Intel Corporation, Santa Clara, CA, USA) and 32~GB of RAM.

\subsubsection{Haematoxylin-based Patch Extraction}
The morphology of cell nuclei is a key biomarker in oncology, enabling pathologists to assess malignancy and grade cancer~\cite{leman2008nuclear, fischer2020nuclear}. In alignment with clinical practice for tumour identification, a haematoxylin-based patch extraction strategy was employed to identify regions with high nuclear density within microscopy images while reducing the computational cost associated with processing large images. This selection was motivated by the biochemical properties of H\&E staining, in which haematoxylin selectively binds to acidic DNA and RNA, staining nuclear structures blue~\cite{chan2014wonderful}. 

Colour thresholding was applied to detect regions with strong haematoxylin staining, thereby enabling the identification of regions with dense nuclei. Using this approach, 20 patches of size $128 \times 128$ pixels were extracted from each microscopy image, corresponding to approximately 10\% of the image area. The extracted patches were subsequently resized to $64 \times 64$ pixels using OpenCV (version 4.12.0) with pixel area relation interpolation, which computes each output pixel value by averaging the intensities of the corresponding input pixels, thereby reducing aliasing artefacts. Finally, min--max normalisation was applied prior to feature extraction.

\subsection{Feature Extraction}
\subsubsection{Computation of Tchebichef Moments}
The Tchebichef polynomials used in this study were computed using the numerically stable order-wise recurrence algorithm proposed by Camacho-Bello and Rivera-Lopez~\cite{algorithm}. This algorithm was selected due to its demonstrated numerical stability at higher polynomial orders and its suitability for the image resolutions and moment orders considered in this study.

The mathematical formulation and stability properties of this algorithm are detailed in Section~\ref{sec:tchebichef_math}. Using the resulting orthonormal polynomials, the TMs were computed according to Equation~(\ref{eq:tm_stable_one}). The implementation followed the order-wise recurrence procedure summarised in Algorithm~\ref{alg:polynomials}. To improve computational efficiency, a lookup table of precomputed Tchebichef polynomials was employed. The computation was implemented in Python to enable seamless integration with commonly used machine learning libraries. The TMs were then calculated using Equation~(\ref{eq:tm_stable_one}). 

\begin{algorithm}[htbp]
\caption{Camacho-Bello and Rivera-Lopez~\cite{algorithm} approach to computing high-order Tchebichef polynomials.}
\label{alg:polynomials}
\KwIn{$N$ (Dimension of the image)}
\KwOut{Orthonormal Tchebichef polynomials $\{\tilde{t}_0(x), \tilde{t}_1(x), \ldots, \tilde{t}_{N-1}(x) \}$}

$w \gets 2x - N + 1$  \tcp*{$\forall x = 0, 1, 2, \ldots, N-1$}

$w_1 \gets \sqrt{\frac{N^2 - 1}{3}}$\;

$\tilde{t}_0(x) \gets \frac{1}{\sqrt{N}}$\tcp*{Initialise $\tilde{t}_0(x)$}

$\tilde{t}_1(x) \gets \frac{w}{w_1} \cdot \tilde{t}_0(x)$\tcp*{Initialise $\tilde{t}_1(x)$}

\For{$n \gets 2$ \KwTo $N - 1$ \tcp*{Order-wise recurrence relation}}{ 
    $w_2 \gets n \cdot \sqrt{\frac{N^2 - n^2}{(2n+1)(2n-1)}}$\;
    
    $\tilde{t}_{n}(x) \gets \frac{w}{w_2} \cdot \tilde{t}_{n-1}(x) - \frac{w_1}{w_2} \cdot \tilde{t}_{n-2}(x)$\;
    
    $w_1 \gets w_2$\;
    
    $T(x) \gets \tilde{t}_{n}(x)$\;

    \For{$k \gets 0$ \KwTo $n-1$ \tcp*{Gram-Schmidt process}}{ 
        $\tilde{t}_{n}(x) \gets \tilde{t}_{n}(x) - \left[\sum_{x=0}^{N-1} T(x) \cdot \tilde{t}_k(x)\right] \cdot \tilde{t}_k(x)$\;
    }

    $h \gets \sqrt{\sum_{x=0}^{N-1} [\tilde{t}_{n}(x)]^2}$\; 
    
    $\tilde{t}_{n}(x) \gets \frac{\tilde{t}_{n}(x)}{h}$\tcp*{Orthonormalisation}
}
\end{algorithm}
\subsubsection{Feature Representations}
\paragraph{Tchebichef Moments}
As demonstrated in~\cite{kim2025filter}, TMs provide an efficient and accurate mechanism for encoding image features, capturing high-level semantic information while maintaining a compact representation. In this study, TMs are investigated as feature descriptors within a modern machine learning pipeline for histopathological image analysis, with particular emphasis on their robustness and discriminative capability under varying imaging conditions. For feature extraction, histopathology image patches were converted to greyscale, allowing the moments to encode structural and textural information while avoiding the additional complexity introduced by colour channel processing.

\paragraph{Quaternion Tchebichef Moments}
In computational pathology, colour information plays a critical role in accurate tissue characterisation, particularly in histopathological imaging, where staining conveys diagnostically relevant information. To incorporate colour information while preserving the orthogonality and spatial encoding properties of TMs, QTM  were computed using Equation~(\ref{eq:qtm}).

QTMs integrate the three RGB colour channels into a unified quaternion representation, enabling the encoding of inter-channel correlations alongside spatial features. This formulation allows the extraction of comprehensive feature representations that jointly capture tissue structure and colour information within RGB histopathology image patches.

\paragraph{Deep Features}
In addition to TMs and QTMs, deep feature representations were extracted from three convolutional neural network (CNN) architectures to establish baseline performance. Specifically, VGG16~\cite{vgg}, ResNet50~\cite{resnet}, and DenseNet121~\cite{desnet} were selected due to their widespread adoption and demonstrated effectiveness in computational pathology, particularly for breast cancer classification~\cite{pan2022review, bagchi2022multi, aresta2019bach}.

Transfer learning was employed to efficiently obtain deep features using pre-trained models from PyTorch (version 2.7.1). Image patches were propagated through each network up to the final convolutional or fully connected layer, excluding the classification head, to extract high-level, discriminative representations. These architectures offer complementary feature extraction characteristics: VGG16 provides a deep yet sequential structure, ResNet50 incorporates residual connections to facilitate representation learning, and DenseNet121 promotes feature reuse through dense connectivity, which has been shown to be advantageous in medical image analysis.

\subsubsection{Classification}
Breast cancer classification was performed using three classical machine learning classifiers: support vector machines (SVM), Random Forest (RF), and k-nearest neighbours (k-NN). These classifiers were selected due to their widespread use and proven effectiveness in computational pathology and medical imaging applications~\cite{pan2022review, rashidi2019artificial, guido2024overview, boateng2020basic}. Their inclusion enables a comparative evaluation of how different feature representations perform across classifiers with distinct learning mechanisms.

As the primary objective of this study was to compare the representational effectiveness of TM-based features against deep features, no hyperparameter optimisation was performed. All classifiers were trained and evaluated using scikit-learn (version 1.6.1) with standard configurations, ensuring that observed performance differences predominantly reflect the quality of the extracted features rather than the effects of classifier tuning.

Specifically, the SVM classifier employed a radial basis function (RBF) kernel to accommodate the non-linear separability commonly observed in image-derived feature spaces. The Random Forest classifier used 100 trees to provide stable ensemble learning performance, while the k-NN classifier was configured with five neighbours, a commonly adopted setting that balances sensitivity to local structure and generalisation.

\paragraph{Evaluation Metrics}
Classification performance for each feature representation was quantitatively evaluated using three standard metrics: accuracy, precision, and recall. These complementary measures provide a balanced assessment of classification effectiveness, particularly in medical imaging tasks where both overall correctness and class-specific performance are important. Evaluation was conducted on both the original test dataset and the augmented test dataset, enabling analysis of the robustness of TMs and QTMs to noise and artefacts commonly encountered in WSIs.

Accuracy measures the proportion of correctly classified samples and is defined as:
\begin{equation}
    \text{Accuracy} = \frac{TP + TN}{TP + TN + FP + FN} \times 100\%,
\end{equation}
where $TP$ and $TN$ denote true positives and true negatives, and $FP$ and $FN$ denote false positives and false negatives, respectively.

Precision quantifies the proportion of correctly predicted positive samples among all samples predicted as positive:
\begin{equation}
    \text{Precision} = \frac{TP}{TP + FP} \times 100\%,
\end{equation}
while recall measures the proportion of correctly identified positive samples among all actual positive samples:
\begin{equation}
    \text{Recall} = \frac{TP}{TP + FN} \times 100\% .
\end{equation}

Together, these metrics provide a comprehensive evaluation of classification performance by capturing the trade-off between false positive and false negative errors, which is particularly critical in breast cancer diagnosis.

\section{Results}
\subsection{Order Variation Analysis for Tchebichef Moments}

\begin{figure}[htbp]
    \centering
    \begin{subfigure}[b]{0.3\textwidth}
         \centering
         \includegraphics[width=\textwidth]{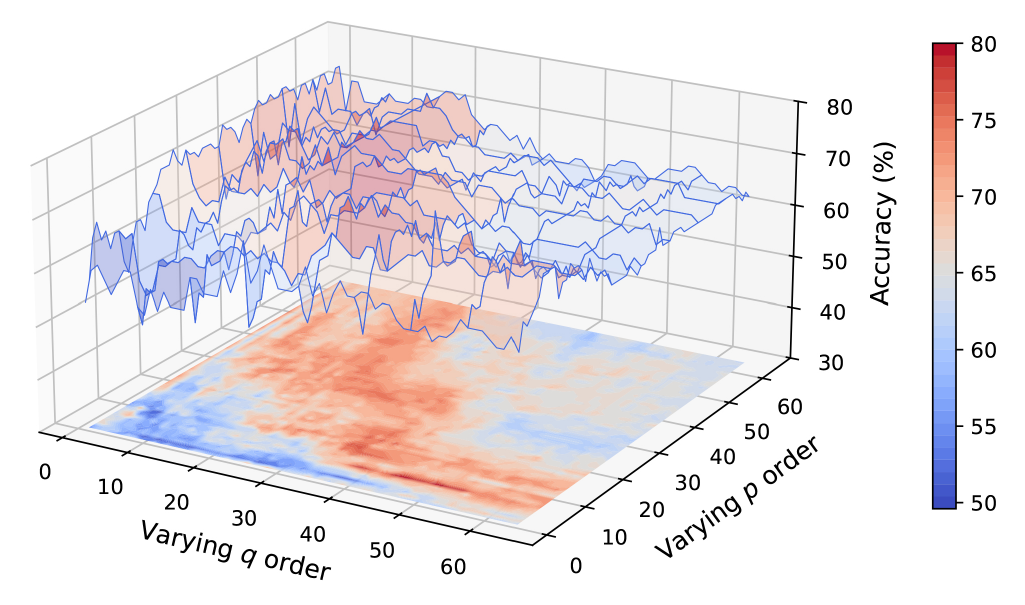}
         \caption{}
         \label{fig:tm_order_acc_svm}
     \end{subfigure}
     \begin{subfigure}[b]{0.3\textwidth}
         \centering
         \includegraphics[width=\textwidth]{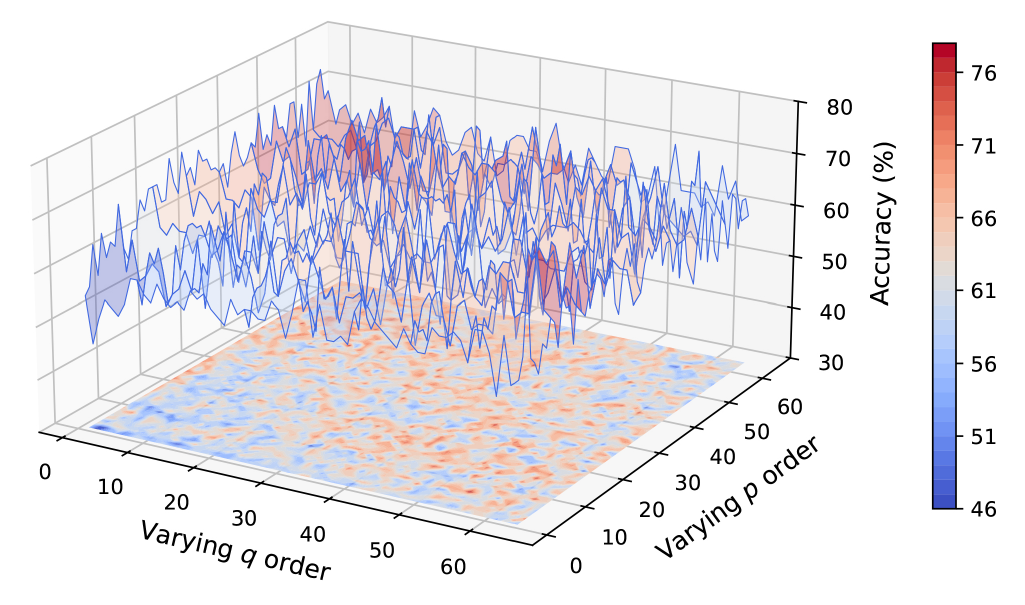}
         \caption{}
     \end{subfigure}
     \begin{subfigure}[b]{0.3\textwidth}
         \centering
         \includegraphics[width=\textwidth]{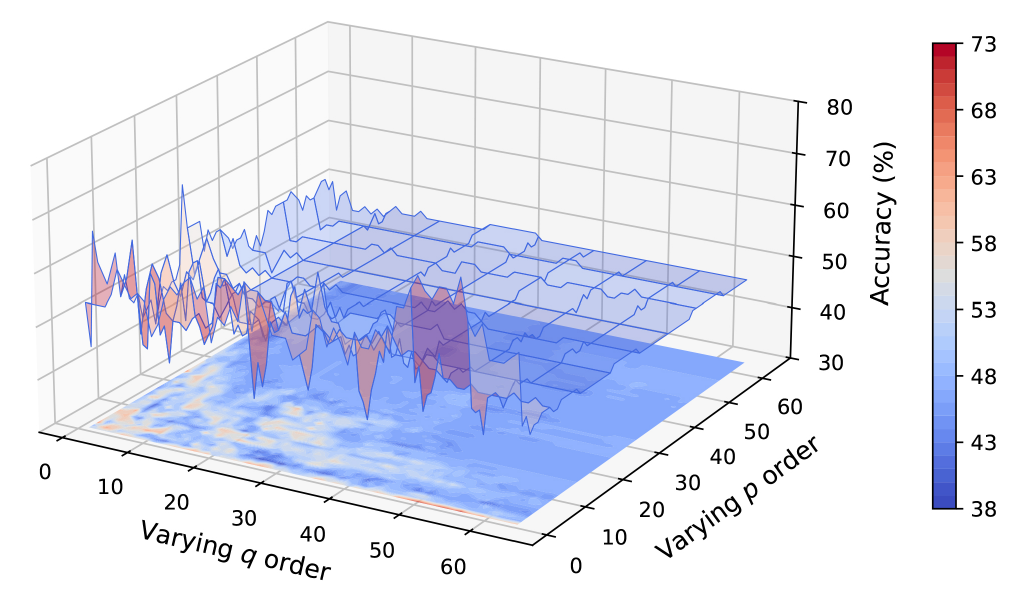}
         \caption{}
     \end{subfigure}
    \caption{Effect of TM order on classification accuracy. The 3D surface represents the performance landscape, while the contour projection highlights regions of optimal and suboptimal performance. (a) SVM; (b) Random Forest; (c) k-NN.}
    \label{fig:tm_order_acc}
\end{figure}

\begin{figure}[htbp]
    \centering
    \begin{subfigure}[b]{0.3\textwidth}
         \centering
         \includegraphics[width=\textwidth]{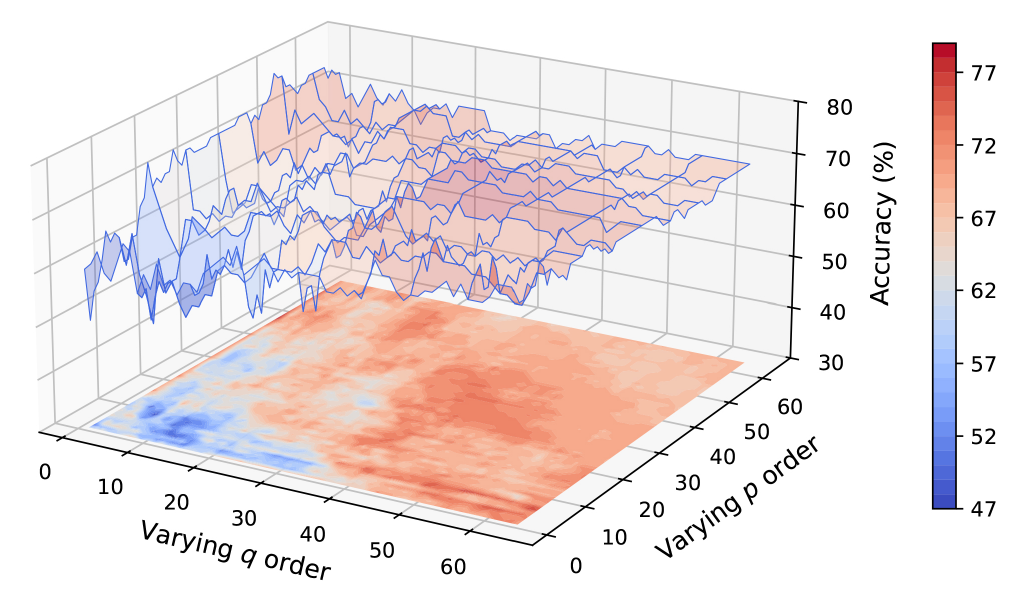}
         \caption{}
     \end{subfigure}
     \begin{subfigure}[b]{0.3\textwidth}
         \centering
         \includegraphics[width=\textwidth]{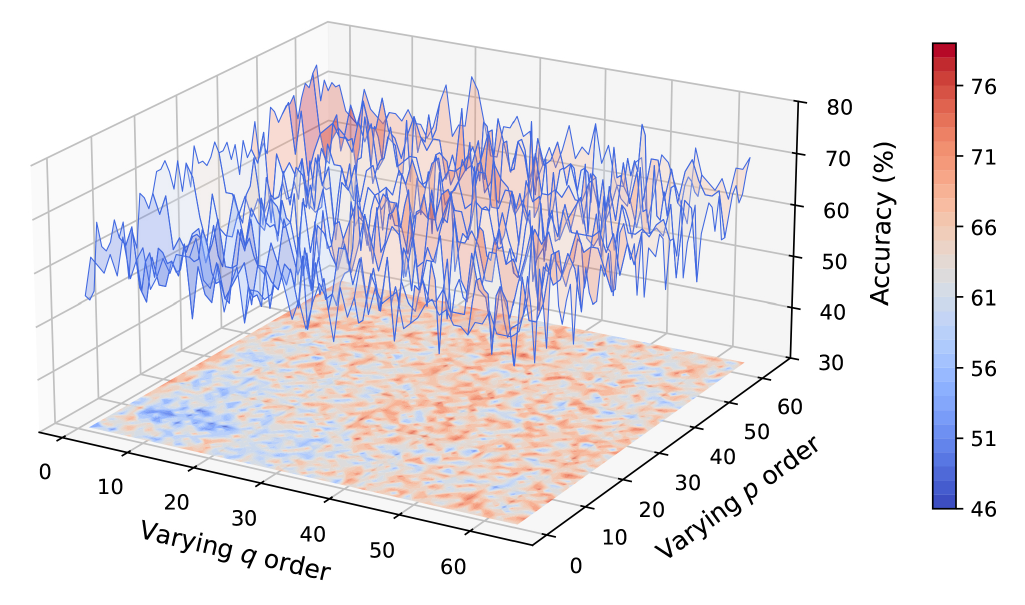}
         \caption{}
     \end{subfigure}
     \begin{subfigure}[b]{0.3\textwidth}
         \centering
         \includegraphics[width=\textwidth]{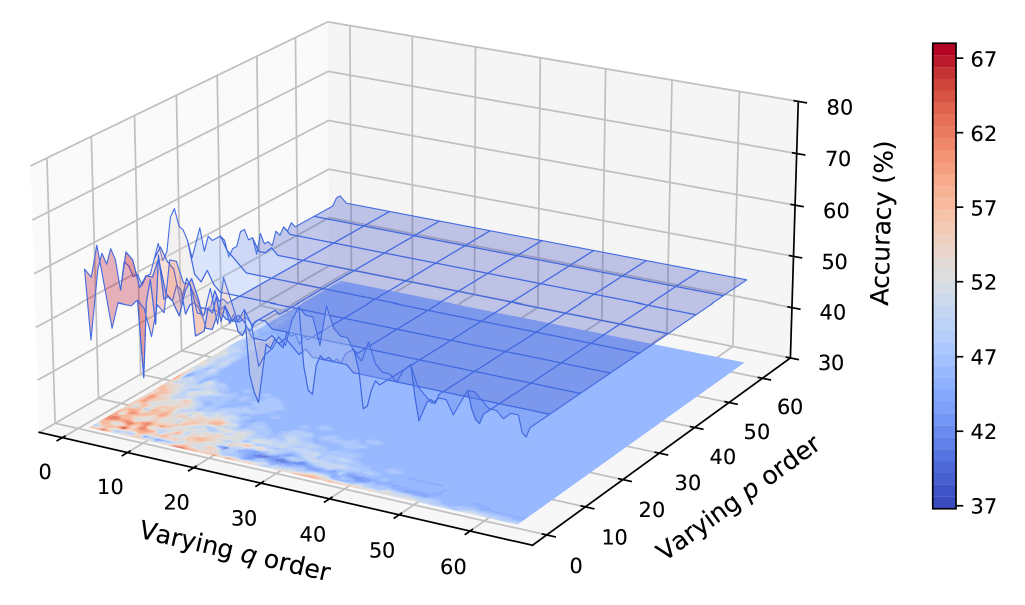}
         \caption{}
     \end{subfigure}
    \caption{Effect of QTM order on classification accuracy. The 3D surface represents the performance landscape, while the contour projection highlights regions of optimal and suboptimal performance. (a) SVM; (b) Random Forest; (c) k-NN.}
    \label{fig:qtm_order_acc}
\end{figure}

To investigate the influence of moment order on classification performance, varying orders of TMs and QTMs were used as input features to train and evaluate the classifiers. Classification accuracy was used to characterise moment-order sensitivity on the test dataset. This exploratory analysis investigated lower-order information retention, symmetric and asymmetric order combinations, and the relationship between feature dimensionality and performance. It was not intended to establish an independently validated optimal configuration. Maximum observed test-set accuracies may be subject to selection-induced optimism. Figures~\ref{fig:tm_order_acc} and~\ref{fig:qtm_order_acc} illustrate the relationship between moment order and classification accuracy for TMs and QTMs, respectively. It is important to note that the reported accuracy at a given order corresponds to the use of all moment coefficients up to that order, rather than only the coefficients at that specific order. Overall, the results indicate that no single moment order is universally optimal across classifiers, underscoring the importance of careful order selection when using TM-based features.

For TMs, the best-performing observed configuration for the SVM classifier was observed at $p = 7$ and $q = 44$, yielding an accuracy of 80\%. The lowest performance occurred when both moment orders were below 30. Higher accuracies were obtained when low orders in one dimension were combined with higher orders in the other, suggesting that a mixture of coarse and fine spatial information is beneficial for SVM-based classification. In contrast, performance declined when high orders were simultaneously included in both dimensions, indicating potential redundancy or noise amplification.

For the k-NN classifier, high performance was consistently observed at low $p$ orders irrespective of $q$, with a maximum accuracy of 72.50\% achieved at $p = 1$ and $q = 56$. A similar, though weaker, trend was observed for low $q$ orders. The Random Forest classifier did not exhibit a clear monotonic relationship between accuracy and moment order, with performance fluctuating across configurations. The highest Random Forest accuracy of 77.50\% was achieved at $p = 5$ and $q = 44$. Although no definitive trend was observed, combinations involving very low orders generally resulted in poorer performance. Across all classifiers, the most favourable results were obtained when low $p$ orders were combined with higher $q$ orders, with approximately symmetrical behaviour observed along the line $p = q$.

The QTMs (Fig.~\ref{fig:qtm_order_acc}) exhibited distinct behaviour compared to TMs for the SVM and k-NN classifiers, while similar trends were observed for the Random Forest classifier. For Random Forest, accuracy again fluctuated without a clear dependence on moment order, with the highest accuracy of 78.75\% achieved at $p = 46$ and $q = 41$. For the SVM classifier, performance was lowest at small orders ($p < 10$ and $q < 30$), but increased substantially at higher orders. Unlike TMs, QTMs did not exhibit notable performance degradation at high orders, with the highest SVM accuracy of 78.75\% achieved at $p = 47$ and $q = 1$. In contrast, k-NN performance with QTMs was strongest at low orders ($p < 10$ and $q < 20$), with a maximum accuracy of 67.50\% at $p = 3$ and $q = 5$. As with TMs, QTMs exhibited approximately symmetrical behaviour along $p=q$.

\subsection{Comparison of Tchebichef Moments and Deep Features}

The best-performing observed TM and QTM configurations identified on the test set for each classifier were used to conduct a comparative evaluation against deep feature representations. Each classifier was trained and evaluated on the BACH 2018 dataset using different feature extractors to assess whether moment-based features can compete with deep learning–based representations. Table~\ref{tab:combined_result} summarises the classification performance of the selected TM and QTM configurations alongside deep features extracted from VGG16, ResNet50, and DenseNet121 across SVM, Random Forest, and k-NN classifiers.

For the SVM classifier, TMs achieved an accuracy of 80.00\%, while the highest performance was obtained using DenseNet121 features, with an accuracy of 81.25\%. Although DenseNet121 produced the best overall result, both TMs and QTMs outperformed VGG16- and ResNet50-based features while using substantially fewer features. This highlights the strong representational efficiency of TMs relative to deep features.

In the case of the Random Forest classifier, both TM and QTM features outperformed all deep feature representations. The highest accuracy of 78.75\% was achieved using QTMs with 7,544 features, while TMs attained a comparable accuracy of 77.50\% using only 220 features, demonstrating a clear computational advantage. These results indicate that Random Forest classifiers are particularly well-suited to moment-based feature representations.

For the k-NN classifier, deep features consistently outperformed moment-based features, suggesting a stronger compatibility between deep representations and distance-based classification methods. The highest k-NN accuracy of 80.00\% was achieved using both ResNet50 and DenseNet121 features. However, TMs achieved the highest precision of 81.36\%, despite their lower overall accuracy.

Overall, TMs demonstrated competitive classification performance across multiple classifiers while requiring significantly fewer features than deep learning–based representations. This reduction in feature dimensionality directly translates to lower computational cost and improved efficiency. The results indicate that TMs provide an effective and compact feature representation for histopathological image analysis and remain a practical alternative to deep features within modern machine learning pipelines for computational pathology.

\begin{table}[htbp]
\centering
\caption{Comparison of TM-based and deep features across different classifiers: 
(\textbf{a}) SVM; (\textbf{b}) Random Forest; (\textbf{c}) k-NN. Bold values indicate the best performance for each evaluation metric within each classifier.}
\label{tab:combined_result}
\small{
\begin{minipage}{\textwidth}
\centering
\subcaption{}
\begin{tabular}{l c c c c}
\toprule
\multirow{2}{*}{\textbf{Feature Extractor}} & 
\multirow{2}{*}{\begin{tabular}[c]{@{}c@{}}\textbf{Number of}\\ \textbf{Features}\end{tabular}} & 
\multicolumn{3}{c}{\textbf{SVM}} \\
\cmidrule(lr){3-5}
 & & \textbf{Accuracy (\%)} & \textbf{Precision (\%)} & \textbf{Recall (\%)} \\
\midrule
TMs & 308  & 80.00 & 80.00 & 79.70 \\
QTMs & 188  & 78.75 & 78.66 & 78.54  \\
VGG16              & 4096  & 72.50 & 73.29 & 73.89  \\
ResNet50           & 2048 & 75.00 & 75.80 & 76.47 \\
DenseNet121        & 1024 & \textbf{81.25} & \textbf{81.80} & \textbf{81.94}  \\
\bottomrule
\end{tabular}
\end{minipage}

\vspace{1em}

\begin{minipage}{\textwidth}
\centering
\subcaption{}
\begin{tabular}{l c c c c}
\toprule
\multirow{2}{*}{\textbf{Feature Extractor}} & 
\multirow{2}{*}{\begin{tabular}[c]{@{}c@{}}\textbf{Number of}\\ \textbf{Features}\end{tabular}} & 
\multicolumn{3}{c}{\textbf{Random Forest}} \\
\cmidrule(lr){3-5}
 & & \textbf{Accuracy (\%)} & \textbf{Precision (\%)} & \textbf{Recall (\%)} \\
\midrule
TMs & 220  & 77.50 & 77.46 & 77.18 \\
QTMs & 7544  & \textbf{78.75} & \textbf{79.01} & \textbf{79.10}\\
VGG16              & 4096  & 75.00 & 75.24 & 75.11 \\
ResNet50           & 2048 & 71.25 & 72.12 & 72.92 \\
DenseNet121        & 1024 & 72.50 & 73.29 & 73.89 \\
\bottomrule
\end{tabular}
\end{minipage}

\vspace{1em}

\begin{minipage}{\textwidth}
\centering
\subcaption{}
\begin{tabular}{l c c c c}
\toprule
\multirow{2}{*}{\textbf{Feature Extractor}} & 
\multirow{2}{*}{\begin{tabular}[c]{@{}c@{}}\textbf{Number of}\\ \textbf{Features}\end{tabular}} & 
\multicolumn{3}{c}{\textbf{k-NN}} \\
\cmidrule(lr){3-5}
 & & \textbf{Accuracy (\%)} & \textbf{Precision (\%)} & \textbf{Recall (\%)} \\
\midrule
TMs & 56  & 72.50 & \textbf{81.36} & 74.42 \\
QTMs & 60  & 67.50 & 67.54 & 66.75 \\
VGG16              & 4096  & 77.50 & 77.56 & 77.42  \\
ResNet50           & 2048 & \textbf{80.00} & 80.08 & 79.92 \\
DenseNet121        & 1024 & \textbf{80.00} & 80.45 & \textbf{80.45} \\
\bottomrule
\end{tabular}
\end{minipage}
}
\end{table}

\subsection{Noise and Artefact Robustness Analysis}
The robustness results are conditional on the configurations evaluated and do not constitute independent external validation. The augmented noise and artefact dataset described in Section~\ref{sec:Noise and Artefact Augmentation} was used to evaluate the robustness of the different feature extraction methods under degraded imaging conditions. Classification accuracy was selected as the primary evaluation metric to assess whether TMs can maintain discriminative capability in the presence of noise and artefacts. The classification accuracies obtained across varying noise and artefact levels are reported in Table~\ref{tab:combined_noise_results}.

\begin{sidewaystable}[htbp]
\caption{Effect of noise and artefacts on TM-based and deep feature 
classification accuracy (\%) across SVM, Random Forest, and k-NN. 
Bold values indicate the highest accuracy under each degradation 
condition within each classifier.}
\label{tab:combined_noise_results}
\centering
\small{
\begin{tabular}{l
                c c c c 
                c c c c 
                c c c c 
               }
\toprule
\textbf{Feature Extractor} & 
\multicolumn{4}{c}{\textbf{Gaussian Noise}} & 
\multicolumn{4}{c}{\textbf{Blur}} & 
\multicolumn{4}{c}{\textbf{JPEG Compression}} \\
\cmidrule(lr){2-5}\cmidrule(lr){6-9}\cmidrule(lr){10-13}
 & \textbf{1\%} & \textbf{5\%} & \textbf{10\%} & \textbf{20\%} &
   \textbf{3$\times$3} & \textbf{5$\times$5} & 
   \textbf{11$\times$11} & \textbf{21$\times$21} &
   \textbf{Q20} & \textbf{Q10} & \textbf{Q5} & \textbf{Q1} \\
\midrule
\multicolumn{13}{c}{\textbf{SVM}} \\
\midrule
TMs & 80.00 & 77.50 & 68.75 & \textbf{67.50} 
& 80.00 & 80.00 & \textbf{77.50} & \textbf{76.25} 
& 77.50 & \textbf{76.25} & \textbf{71.25} & \textbf{68.75} \\

QTMs & 76.25 & 65.00 & 53.75 & 53.75 
& 78.75 & 78.75 & 73.75 & 70.00 
& 62.50 & 63.75 & 65.00 & 56.25 \\

VGG16 & 72.50 & 70.00 & 63.75 & 60.00 
& 72.50 & 72.50 & 72.50 & 70.00 
& 70.00 & 70.00 & 61.25 & 46.25 \\

ResNet50 & 76.25 & 72.50 & 68.75 & 53.75 
& 76.25 & 76.25 & 71.25 & 70.00 
& 61.25 & 48.75 & 46.25 & 46.25 \\

DenseNet121 & \textbf{81.25} & \textbf{83.75} & \textbf{71.25} & 65.00 
& \textbf{81.25} & \textbf{81.25} & \textbf{77.50} & 72.50 
& \textbf{85.00} & 75.00 & 70.00 & 65.00 \\
\midrule
\multicolumn{13}{c}{\textbf{Random Forest}} \\
\midrule
TMs & \textbf{77.50} & 72.50 & 68.75 & 63.75 
& 76.25 & 75.00 & 67.50 & 66.25 
& 72.50 & 65.00 & 66.25 & \textbf{66.25} \\

QTMs & 75.00 & 50.00 & 52.50 & 56.25 
& \textbf{77.50} & \textbf{78.75} & 71.25 & \textbf{70.00} 
& 51.25 & 53.75 & 48.75 & 47.50 \\

VGG16 & 75.00 & 75.00 & 68.75 & \textbf{68.75} 
& \textbf{77.50} & 76.25 & \textbf{77.50} & \textbf{70.00} 
& \textbf{77.50} & \textbf{75.00} & \textbf{73.75} & 45.00 \\

ResNet50 & 67.50 & 68.75 & 66.25 & 65.00 
& 68.75 & 73.75 & 68.75 & 66.25 
& 73.75 & 71.25 & 56.25 & 51.25 \\

DenseNet121 & 73.75 & \textbf{76.25} & \textbf{72.50} & 61.25 
& 73.75 & 73.75 & 70.00 & \textbf{70.00} 
& 72.50 & 62.50 & 67.50 & 53.75 \\
\midrule
\multicolumn{13}{c}{\textbf{k-NN}} \\
\midrule
TMs & 68.75 & 63.75 & 63.75 & 57.50 
& 66.25 & 67.50 & 63.75 & 65.00 
& 70.00 & 57.50 & 58.75 & 51.25 \\

QTMs & 67.50 & 63.75 & 58.75 & 62.50 
& 67.50 & 67.50 & 65.00 & 67.50 
& 60.00 & 62.50 & 65.00 & 52.50 \\

VGG16 & 77.50 & \textbf{76.25} & 58.75 & \textbf{63.75} 
& 77.50 & 78.75 & \textbf{75.00} & 73.75 
& \textbf{77.50} & \textbf{76.25} & 62.50 & \textbf{61.25} \\

ResNet50 & \textbf{80.00} & 73.75 & 65.00 & 60.00 
& \textbf{80.00} & 77.50 & \textbf{75.00} & \textbf{76.25} 
& 70.00 & 65.00 & 66.25 & 53.75 \\

DenseNet121 & 76.25 & 72.50 & \textbf{68.75} & 61.25 
& 78.75 & \textbf{80.00} & 71.25 & 67.50 
& 75.00 & 70.00 & \textbf{71.25} & 60.00 \\
\bottomrule
\end{tabular}
}
\end{sidewaystable}

\subsection{Computational Comparison Analysis}
A comparative analysis of memory usage and computational time was conducted to assess the efficiency of each feature extraction approach. Table~\ref{tab:feature_extraction_comparison} summarises the monitored computational metrics. The results reveal substantial differences in memory consumption, feature extraction time, and classifier training time across the evaluated feature representations.

QTMs incurred the highest memory usage, requiring approximately 6.7~KB per patch. In addition, the method relies on precomputed Tchebichef polynomials stored as compressed NumPy arrays, occupying approximately 33~KB of memory. This represents an additional overhead specific to moment-based feature extraction. In contrast, DenseNet121 required less than 1~KB per patch and benefited from internal memory optimisations in PyTorch, including batch processing and memory buffer reuse~\cite{pytorch}.

In terms of computational efficiency, TMs exhibited the lowest feature extraction and classifier training times, requiring less than 1~ms per patch for feature computation and under 1~s for classifier training. Deep feature extractors, such as DenseNet121 and VGG16, required substantially longer extraction times, reaching up to 24~ms per patch. Despite this increase in extraction time, classifier training times for deep features were comparable to those of TMs. QTMs exhibited the longest average classifier training time among the evaluated methods, potentially reflecting the higher feature dimensionality of selected QTM configurations.

Overall, these results highlight a clear trade-off between feature complexity and computational efficiency. While deep features provide rich representations, TMs offer a substantially more efficient alternative, achieving rapid feature extraction with low memory requirements, which is particularly advantageous for large-scale WSI analysis.

\begin{table}[htbp]

\centering
\caption{Comparison of feature extractors: RAM usage per patch, average feature extraction time per patch, and average training time of three classifiers. Bold values indicate the lowest value for each computational metric.}
\label{tab:feature_extraction_comparison}
\small{
\begin{tabular}{l c c c}
\hline
\textbf{Feature Extractor} & 
\begin{tabular}[c]{@{}c@{}}\textbf{RAM}\\ \textbf{(KB/patch)}\end{tabular} & 
\begin{tabular}[c]{@{}c@{}}\textbf{Feature Extraction}\\ \textbf{Time (ms/patch)}\end{tabular} & 
\begin{tabular}[c]{@{}c@{}}\textbf{Average Training}\\ \textbf{Time (s)}\end{tabular} \\
\hline
TMs & 2.46 & \textbf{0.73} & \textbf{0.12} \\
QTMs & 6.69 & 0.98 & 0.95 \\
VGG16              & 2.27 & 18.94 & 0.47 \\
ResNet50           & 0.91 & 14.64 & 0.39 \\
DenseNet121        & \textbf{0.58} & 24.21 & 0.39 \\
\hline
\end{tabular}
}
\end{table}

\section{Discussion}
The capacity of TMs to encode discriminative visual characteristics in WSIs was previously investigated in~\cite{kim2025filter}, highlighting the potential of discrete orthogonal moments for computational pathology applications. Prior studies have demonstrated that TM-based features can outperform conventional handcrafted descriptors in histopathological image analysis~\cite{nava2015classification}, while extensions such as quaternion Tchebichef–Krawtchouk moments have further improved classification performance and robustness to noise~\cite{el2025breast}. 

Despite these promising findings, direct and systematic comparisons between moment-based feature representations and deep learning-based features remain limited in the literature. This work addresses this gap by providing a comprehensive evaluation of TMs and quaternion TMs against widely used deep feature extractors within a unified breast cancer histopathology classification framework. By analysing classification performance, robustness to noise and artefacts, and computational efficiency, this study clarifies the practical strengths and limitations of TM-based representations relative to deep features in contemporary computational pathology pipelines.

\subsection{Performance and Robustness of Tchebichef Moments}
The comparative analysis demonstrates that TMs and QTMs are competitive with deep feature representations across multiple classifiers. Moment-based features outperformed deep features when paired with the Random Forest classifier and surpassed VGG16- and ResNet50-based features when used with the SVM. The highest performance for moment-based representations was achieved with the SVM classifier, where TMs and QTMs attained accuracies of 80.00\% and 78.75\%, respectively. Notably, the performance of TMs and QTMs remained comparable between clean and distorted data, suggesting that colour information contributes marginally to classification performance in this setting and that the structural information captured by the moments is sufficient for discriminating malignant from non-malignant tissue.

In contrast, the k-NN classifier exhibited reduced performance for moment-based features, particularly for QTMs, where accuracy decreased to 67.50\%. This behaviour indicates a mismatch between the global, holistic nature of moment-based feature representations and the local, distance-based similarity assumptions underlying k-NN classification. As reported by Alfeilat \textit{et al.}~\cite{abu2019effects}, the performance of k-NN is highly sensitive to the choice of distance metric, suggesting that conventional metrics such as Euclidean distance may not be well-suited for moment-based features. These findings imply that TMs are more compatible with classifiers capable of exploiting global feature distributions, such as SVMs and Random Forests, rather than nearest-neighbour approaches.

Moment-based features also demonstrated strong robustness to noise and artefacts. Although they did not consistently outperform deep features in terms of absolute accuracy, they exhibited markedly more stable performance across increasing levels of distortion. A clear trend emerged in which deep features performed better under mild degradation, while moment-based features retained higher accuracy under severe noise and artefact conditions. This observation is consistent with prior studies indicating that discrete orthogonal moments possess inherent robustness to noise~\cite{kaur2018comprehensive}. From a practical perspective, this suggests that moment-based representations are well-suited for developing analysis pipelines that remain reliable in noisy, low-quality, or adversarial imaging environments. Furthermore, additional robustness could be achieved through the incorporation of moment invariants~\cite{coatrieux2008moment}, although this was beyond the scope of the present study.

It is important to note that all classifiers were trained exclusively on clean data. Incorporating noisy or distorted samples during training may further improve robustness, particularly at higher degradation levels. In addition, the evaluated moment-order configurations were selected based on the exploratory analysis of clean test data, and independently validated order selection strategies specifically designed for degraded data could be investigated in future work. These findings indicate that TM-based pipelines retain untapped potential for real-world clinical applications, where image quality is often imperfect. Overall, the results demonstrate that TMs provide a stable and robust alternative to deep features, with SVM emerging as the most suitable classifier for balancing classification accuracy and resilience to noise and artefacts.

\subsection{Effect of Order Variation}
The results demonstrate that while TMs can be competitive with deep features, their performance is strongly dependent on the choice of moment order. The order variation analysis showed that selecting appropriate combinations of $p$ and $q$ is critical for capturing relevant spatial information, which in turn directly influences classification performance. Moment orders were systematically varied to identify the combinations that maximise accuracy for each classifier and to investigate whether intra-moment redundancy at higher orders, as reported in~\cite{kim2025filter}, adversely affects performance.

Distinct behaviours were observed not only between TMs and QTMs, but also across different classifiers, underscoring the importance of careful feature selection in moment-based image analysis. Although lower-order moments are commonly recommended due to their compactness and reduced redundancy~\cite{nava2015classification, di2023potential}, the present results indicate that this strategy is not universally optimal. For instance, when TMs were used with the SVM classifier, the highest accuracy was achieved by combining low and high orders across different dimensions, whereas performance declined when both $p$ and $q$ were simultaneously low or high. This suggests that classification performance depends not only on intra-moment redundancy, but also on the nature of the captured information, with low-order moments encoding coarse structural features and higher-order moments contributing finer spatial details.

In contrast, QTMs paired with the SVM classifier exhibited consistently high performance at larger orders, indicating that quaternion moments can encode more complex, multi-dimensional information without suffering from the same redundancy effects observed in higher-order TMs. This behaviour is likely attributable to the ability of QTMs to jointly capture spatial and inter-channel colour relationships, thereby enriching the feature representation.

For the Random Forest classifier, no clear performance trends were observed with respect to moment order for either TMs or QTMs. This reduced sensitivity to order selection can be attributed to the ensemble learning mechanism of Random Forests, which aggregates information from multiple feature subsets and thereby mitigates the impact of suboptimal order choices. Nevertheless, lower-order subsets generally resulted in reduced accuracy, challenging the common practice of relying predominantly on low-order moments. Conversely, the k-NN classifier achieved its highest performance only with low $p$ or $q$ orders, suggesting that distance-based classifiers benefit from feature representations dominated by global patterns rather than the complex, high-frequency information captured by higher-order moments.

Overall, these findings indicate that the conventional use of exclusively low-order moments is suboptimal for SVM and Random Forest classifiers. Moreover, the intra-moment redundancy associated with higher-order moments appears to primarily affect k-NN and, to a lesser extent, TMs combined with SVM, suggesting that redundancy is not a dominant limitation in most moment-based classification settings. From a practical standpoint, effective pipelines should incorporate a carefully selected subset of low-to-mid order moments, balancing the global structural information encoded by lower orders with the detailed spatial information captured at higher orders, while avoiding excessive redundancy. The observed benefits of selective moment usage are consistent with the findings reported in our previous study~\cite{kim2025filter}.

\subsection{Computational Considerations}
The computational comparison revealed clear trade-offs between moment-based and deep learning-based feature extraction methods in terms of memory usage, feature extraction time, and classifier training time. Both TMs and QTMs achieved sub-millisecond feature extraction times, making them highly efficient for rapid processing. However, this computational speed is accompanied by increased memory demands during feature extraction. For instance, QTMs required approximately 6.69~KB of memory per patch, compared with less than 1~KB for ResNet50 and DenseNet121. This higher memory consumption primarily arises from the multi-dimensional nature of quaternion moment computations.

In addition, moment-based feature extraction introduces an additional memory overhead of approximately 33~KB for storing precomputed Tchebichef polynomials, which are used to accelerate moment calculations. While this overhead is fixed and independent of the number of patches processed, it nonetheless contributes to the overall memory footprint. In contrast, deep learning-based feature extraction requires substantially longer processing times, exceeding 10~ms per patch, but benefits from lower memory usage due to optimised batch processing, efficient memory allocation, and buffer reuse within the PyTorch framework~\cite{pytorch}. Notably, despite their longer extraction times, deep feature representations generally resulted in shorter classifier training times compared with QTMs.

These findings indicate that although TMs offer lower computational complexity and faster feature extraction, the current implementation is more memory-intensive than deep learning-based approaches. It is important to emphasise that the deep learning models employed in this study benefit from extensive optimisation, including highly efficient memory management strategies developed over many years. In contrast, the Tchebichef and quaternion moment implementations used in this work were not explicitly optimised for memory efficiency. As such, the observed differences in memory consumption should be interpreted in this context. Applying similar optimisation strategies, such as batch processing, improved memory allocation, and buffer management, to moment-based feature extraction could substantially reduce memory usage while preserving computational speed.

Furthermore, both TMs and QTMs required substantially fewer features than deep learning-based methods, with the exception of QTMs combined with the Random Forest classifier, which utilised 7,544 features. The most compact representation was achieved using TMs with the k-NN classifier, requiring only 56 features. Overall, TMs demonstrate not only strong computational efficiency but also competitive memory usage, with considerable scope for further optimisation. These characteristics highlight their potential suitability for real-time and resource-constrained clinical applications, where rapid processing and predictable computational costs are essential.

\subsection{Practical Recommendations}
This study evaluated the adaptability of TMs within a modern machine learning pipeline for histopathological image analysis, using breast cancer classification as a representative case study. The results demonstrate that both TMs and QTMs can achieve competitive performance when compared with deep features extracted using VGG16, ResNet50, and DenseNet121. Robustness analyses further revealed that moment-based features maintain strong resilience to common noise and artefacts encountered in WSIs. Notably, TMs consistently exhibited greater robustness than QTMs, suggesting that explicitly encoding inter-channel colour relationships may reduce feature reliability under degraded imaging conditions. Overall, these findings support the use of TMs as an efficient and practical feature representation for computational pathology workflows, particularly in scenarios involving severe noise or artefact contamination.

Among the evaluated classifier–feature combinations, TMs coupled with an SVM classifier demonstrated a favourable balance between classification accuracy, robustness, computational efficiency, and memory requirements. Since TMs operate on single-channel images, they require lower computational effort than QTMs, further enhancing their efficiency. These characteristics are especially relevant in computational pathology, where rapid and reliable analysis is essential for improving diagnostic workflows and patient outcomes~\cite{aguiar2025assessing}. Based on the results of this study, asymmetric low–high order combinations warrant consideration in future independently validated model selection. However, this recommendation is specific to the present dataset and task; optimal moment orders may vary across different histopathological datasets. Consequently, explicit feature selection is strongly encouraged rather than relying solely on a fixed subset of lower-order moments, as is commonly suggested in the literature.

Among the deep feature extractors evaluated, DenseNet121 combined with an SVM classifier yielded the highest overall performance and is therefore recommended when deep features are preferred. Furthermore, hybrid approaches that combine TMs with deep features, such as feature concatenation with DenseNet121, represent a promising direction for future work, as previously demonstrated by El Madmoune \textit{et al.}~\cite{el2025breast}. Such hybrid pipelines may leverage the complementary strengths of handcrafted moment-based descriptors and learned deep representations to further improve classification performance in computational pathology.

\subsection{Limitations and Future Work}
The moment-order analysis used the test set; comparisons involving configurations selected from this analysis are exploratory rather than independent estimates of generalisation. The split membership of the stain-normalisation reference and patient-level separation could not be independently verified from the available records. Despite the promising performance of TMs in breast cancer classification, several limitations of this study should be acknowledged. First, the evaluation was restricted to a single dataset and a binary grouping of diagnostic categories, which may limit the generalisability of the findings to other tumour types, staining protocols, or imaging conditions. Histopathological data can vary substantially across laboratories and acquisition settings, and such variability was not explicitly addressed in this work. Furthermore, the analysis was confined to a binary classification task (malignant vs.\ non-malignant), whereas clinical diagnosis often involves multi-class decision-making across multiple tumour grades or subtypes. Although this deliberate simplification was adopted to isolate and assess the representational capability of TMs, it restricts insight into their applicability in more complex diagnostic scenarios.

Future work should aim to address these limitations by extending the evaluation to multiple datasets and malignant subtypes, thereby enabling a more rigorous assessment of robustness and generalisability. Incorporating datasets with diverse staining protocols and acquisition conditions would further strengthen the conclusions regarding real-world applicability. Additionally, moving beyond binary classification towards multi-class frameworks would better reflect clinical practice and allow for a more comprehensive evaluation of TMs in complex diagnostic settings. Finally, applying TMs to more challenging, unsimplified classification tasks may provide deeper insights into their strengths and limitations as feature representations across heterogeneous computational pathology workflows. Collectively, these directions would help to further validate the practical utility of TMs in histopathological image analysis.

\section{Conclusion}
The performance of TMs and QTMs was evaluated against deep features for histopathological image classification. The results demonstrated that TMs coupled with an SVM classifier offer competitive accuracy, strong robustness to image distortions, and superior computational efficiency. Compared to QTMs, TMs provide a more practical implementation while maintaining high robustness. Among deep feature extractors, DenseNet121 combined with SVM achieved the best performance. The analysis further revealed that classification accuracy is highly sensitive to the choice of moment orders, with low–high order combinations outperforming the common practice of relying solely on lower-order moments. Practically, TMs are recommended for scenarios requiring low-latency processing and compact feature representations, with feature selection employed to determine suitable moment orders for each dataset. Overall, these findings underscore the potential of discrete orthogonal moments as effective and robust feature representations in computational pathology.

\section*{Statements of Ethical Approval}
\noindent
This study used publicly available, anonymised histopathological microscopy images. No human participants were directly involved, and no identifiable patient information was used. Ethical approval and informed consent were therefore not required.

\section*{Funding}
\noindent
This research received no external funding.

\section*{Competing Interests}
\noindent
The authors declare no conflict of interest.

\section*{Data Availability}
\noindent
The BACH 2018 dataset used in this study is available at  \url{https://iciar2018-challenge.grand-challenge.org/} (accessed on 17 June 2025).

\section*{Code Availability}
The original experimental implementation was not available for independent inspection during preparation of this revision. Public availability has not been established.

\section*{Author Contributions}
\noindent
\textbf{KWK:} Conceptualisation, Methodology, Software, Resources, Data curation, Formal analysis, Investigation, Validation, Visualisation, Writing--original draft, Writing--review \& editing.  

\noindent
\textbf{BHSA:} Supervision, Project Administration, Writing--review \& editing.

\section*{Declaration of generative AI and AI-assisted technologies in the manuscript preparation process}
\noindent
During the preparation of this work, the authors used ChatGPT (OpenAI) to assist with language refinement, structural editing, and clarity improvement of the manuscript text.  After using this tool, the authors reviewed and edited the content as needed and take full responsibility for the content of this manuscript.

\bibliographystyle{unsrtnat} 
\bibliography{reference}

\end{document}